\documentclass[lettersize,journal]{IEEEtran}
\usepackage{amsmath,amsfonts}
\usepackage{algpseudocode}
\usepackage{algorithm}
\usepackage{array}
\usepackage[caption=false,font=normalsize,labelfont=sf,textfont=sf]{subfig}
\usepackage{textcomp}
\usepackage{stfloats}
\usepackage{url}
\usepackage{verbatim}
\usepackage{graphicx}
\usepackage{cite}
\usepackage{booktabs}                       
\usepackage{pifont}                         
\usepackage{amssymb}
\usepackage{amsmath}
\usepackage[table,dvipsnames]{xcolor}       
\usepackage{multirow}                       
\usepackage{colortbl}                       
\usepackage{pifont}

\newcommand{\cmark}{\ding{51}}
\newcommand{\xmark}{\ding{55}}

\DeclareRobustCommand{\xiangyurevision}[1]{{\leavevmode\color{black}#1}}

\begin{document}

\title{CR-Grasp: Dexterous Grasp Optimization via Differentiable \\ Contact Refinement}

\author{
Xiangyu Zhang$^{*, 1, 2}$, Zhiyuan Wu$^{*, 2}$, Aiguo Song$^{1\,,\text{\ding{41}}}$, Yongqiang Zhao$^2$, Xuyang Zhang$^2$, Emmanouil Spyrakos-Papastavridis$^2$, Jiankang Deng$^3$, Shan Luo$^{4\,,\text{\ding{41}}}$
\thanks{$^*$ Xiangyu Zhang and Zhiyuan Wu contribute equally to this work.}
\thanks{$^{1, 2}$Xiangyu Zhang is with the School of Instrument Science and Engineering, Southeast University, Nanjing 210096, China, and was with the Department of Engineering, King's College London, Strand, London, WC2R 2LS, United Kingdom.}
\thanks{$^1$Aiguo Song is with the School of Instrument Science and Engineering, Southeast University, Nanjing 210096, China}
\thanks{$^2$Zhiyuan Wu, Yongqiang Zhao, Xuyang Zhang, and Emmanouil Spyrakos-Papastavridis are with the Department of Engineering, King's College London, Strand, London, WC2R 2LS, United Kingdom.}
\thanks{$^3$Jiankang Deng is with Imperial College London, London, SW7 2AZ, United Kingdom.}
\thanks{$^4$Shan Luo is with the Department of Computer Science, University of Oxford, Oxford, OX1 3QD, United Kingdom. He was with the Department of Engineering, King's College London, Strand, London, WC2R 2LS, United Kingdom.}
\thanks{$^{\text{\ding{41}}}$Correspondence to: Aiguo song$<$a.g.song@seu.edu.cn$>$, Shan Luo$<$shan.luo@cs.ox.ac.uk$>$}
}

\maketitle 

\begin{abstract}
Recent dexterous grasp planners can predict diverse grasp poses from visual observations.
However, perception errors or object motion can lead to a mismatch between planned grasps and actual hand-object contacts.
Existing refinement methods use contact feedback during execution, but they regulate finger closure or contact forces without optimizing the grasp pose, require retraining for different hands and sensor layouts, or are limited to predefined contact features or two-finger grasps.
To address these limitations, we propose CR-Grasp, a training-free dexterous grasp optimization framework that refines grasp poses using contact feedback during execution.
By fixing the binary contact readings within each refinement iteration, CR-Grasp obtains a differentiable contact-based objective through forward kinematics and optimizes the wrist pose and finger joint angles toward force closure.
A closed-loop grasping system then executes the optimized grasp and repeats the optimization with updated contacts.
Real-robot experiments show that CR-Grasp improves the average success rate over open-loop execution by 34.7 to 39.3 percentage points across three grasp planners, compared with at most 9.3 for a force-regulation baseline with the same sensing.
Without retuning, it raises the average success rate on a second dexterous hand from 55.7\% to 90.0\%, paving the way for reliable dexterous grasping with binary contact sensing. \textit{Project page:} \url{https://shaneXYZhang.github.io/CR-grasp/}
\end{abstract}


\section{Introduction}

\IEEEPARstart{D}{exterous} grasping with multi-fingered hands is a fundamental capability for robotic manipulation~\cite{bohg2014data-driven}. It supports a wide range of downstream tasks that require holding, lifting, and handling objects of diverse shapes, such as cups and bottles in homes, tools in workshops, and packages in warehouses. With large-scale datasets and generative models, recent grasp planners can predict high-quality dexterous grasps from the visually estimated object geometry, such as object meshes and point clouds~\cite{zhang2024dexgraspnet, wei2024dro, wu2026diffmorphgrasp}. However, these planners compute the grasp pose from a pre-contact visual estimate of the object, and the planned grasp is then executed in an open-loop manner without modification.

This open-loop execution faces two challenges. First, the visual estimate can be inaccurate because of depth noise, occlusion, transparent or specular surfaces~\cite{jiang2024transparent}, and camera-robot calibration drift. The object may also move after perception. Both factors can shift the actual contacts away from the planned ones, leading to unstable grasps. Second, even when the planned pose is reached, grasp stability still depends on the actual contacts formed during execution, including their distribution, frictional support, and force-torque balance. In contrast, humans use tactile signals from the fingertips to monitor contact events and correct their grasps when the actual contacts differ from the predicted ones~\cite{johansson2009coding}. Therefore, visually planned grasps need to be refined with physical contact feedback during execution.

\begin{figure}[!t]
    \centering
    \includegraphics[width=\columnwidth]{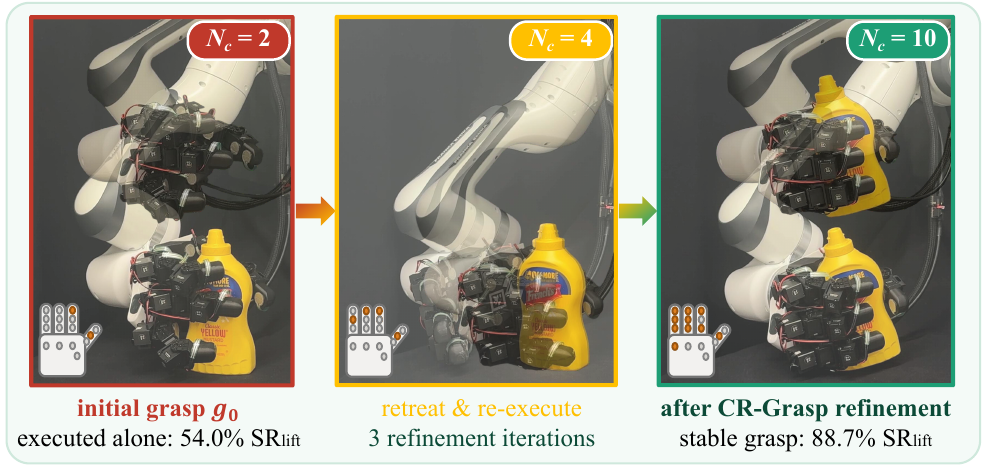}
    \vspace{-1.6em}
    \caption{Key concept of CR-Grasp, which refines a visually planned grasp using the contacts observed during execution. (Left) The initial grasp $\boldsymbol{g}_0$ from an upstream planner is computed from a noisy point cloud and forms two contacts. When executed without refinement, it fails to secure the object (faded overlay). (Middle) CR-Grasp reads the binary contact sensors, optimizes the grasp pose using the observed contact positions and normals, and regrasps the object, repeating this process for up to three iterations. (Right) The refined grasp reaches a more stable configuration and lifts the object (faded overlay). Over the iterations, the number of contacts increases from $N_c{=}2$ to $N_c{=}10$. With T(R,O) Grasp~\cite{fei2025t} as the planner, CR-Grasp increases the average success rate over ten objects from $54.0\%$ to $88.7\%$, and the improvement holds across three planners and two dexterous hands.}
    \label{fig:concept}
    \vspace{-1.2em}
\end{figure}

Once the hand reaches the object, the actual contacts provide physical evidence of grasp stability~\cite{james2021slip}. Existing methods use these contacts during execution through contact-reactive grasping~\cite{hsiao2010contact-reactive, romano2011human}, force regulation~\cite{buss1996dextrous, kim2026realtime}, learning-based refinement~\cite{calandra2018more, wang2025tacrefinenet, wu2019mat}, and contact-based servoing~\cite{liu2022multi, lee2025high}. Contact-reactive grasping methods use contact feedback to regulate finger closure, but they do not optimize the grasp pose. Force-regulation methods redistribute the contact forces on the established contacts while keeping the grasp pose unchanged, and therefore cannot add a contact that the initial grasp missed. Learning-based refinement methods map contact observations to grasp pose corrections, but they require new data and retraining for different hands, sensor layouts, and object distributions. Contact-based servoing methods adjust the grasp without training, but they rely on desired contact features or focus on two-finger antipodal grasps. These limitations underscore the need for a training-free method that optimizes the grasp pose of a multi-fingered hand using the observed hand-object contacts to improve grasp stability.

Optimizing the grasp pose with gradients requires a contact-based grasp stability objective that is differentiable with respect to the grasp pose. However, binary contact readings change discretely as contacts are established or lost, making such an objective discontinuous in the grasp pose. Although the readings themselves are not differentiable, the positions and normals of the contact sensors are differentiable functions of the grasp pose through forward kinematics. By treating the observed readings as fixed within each refinement iteration, we obtain a differentiable objective for grasp pose optimization.

Building on this idea, we propose \textbf{CR-Grasp}, a training-free dexterous grasp optimization framework that refines visually planned grasps using physical contact feedback during execution, as illustrated in Fig.~\ref{fig:concept}. CR-Grasp consists of a differentiable contact optimizer and a closed-loop grasping system. To address the first challenge, the optimizer computes the contact torques about a contact grasp center, which is estimated from the positions and normals of the sensors in contact rather than from the visual estimate of the object. To address the second challenge, the optimizer jointly updates the wrist pose and finger joint angles toward force closure about this center, while a visual proximity term draws the sensors not yet in contact toward the object, favoring new contacts. The closed-loop grasping system executes the optimized grasp, reads the updated contacts, and repeats the optimization, enabling iterative grasp refinement during execution. CR-Grasp is independent of the upstream grasp planner, and it can be applied to different dexterous hands by adapting only the hand kinematics and the calibrated sensor locations, without additional training or parameter retuning.

We evaluated CR-Grasp on a LEAP Hand~\cite{shaw2023leaphand} with 16 binary contact sensors and compared it with open-loop execution and a force-regulation baseline that uses the same sensing. With T(R,O) Grasp~\cite{fei2025t} as the upstream planner, CR-Grasp increases the average success rate over ten objects from 54.0\% to 88.7\%, whereas the force-regulation baseline reaches 60.0\%. Across three grasp planners, CR-Grasp improves the average success rate by 34.7 to 39.3 percentage points. On the Allegro Hand, it reaches an average success rate of 90.0\%, from 55.7\% under open-loop execution, without parameter retuning. CR-Grasp also reduces the deformation of deformable objects and refines grasps in confined spaces where the hand cannot retreat.

The main contributions of this work are summarized as follows.
\begin{itemize}
    \item We propose a differentiable contact optimizer that combines binary contact observations with forward kinematics, enabling gradient-based optimization of the wrist pose and finger joint angles toward force closure about a contact grasp center estimated from the observed contacts.

    \item We develop a closed-loop grasping system that integrates the proposed optimizer to iteratively refine visually planned grasps based on updated hand-object contact observations during execution, without additional training.

    \item We conducted extensive real-robot experiments to evaluate CR-Grasp, demonstrating its effectiveness and generalizability across different grasp planners and dexterous hands, and its robustness in challenging scenarios, including in-process object disturbances, deformable objects, and confined spaces.
\end{itemize}

The rest of this paper is organized as follows. Section~\ref{sec:related} reviews related work on dexterous grasp generation and contact-based grasp refinement. Section~\ref{sec:problem} describes the problem formulation, and Section~\ref{sec:method} presents the proposed CR-Grasp. Section~\ref{sec:experiments} reports the experimental results, Section~\ref{sec:discussion} discusses the findings and limitations, and Section~\ref{sec:conclusion} concludes the paper.

\section{Related Work}
\label{sec:related}

\subsection{Dexterous Grasp Generation}

Existing dexterous grasp generation methods can be categorized into optimization-based and learning-based approaches. Optimization-based methods synthesize grasp poses from contact mechanics and grasp stability criteria, such as force closure~\cite{ferrari1992planning, ponce1993characterizing, bicchi2000robotic, miller2004graspit, prattichizzo2008grasping, roa2015grasp}. To facilitate grasp optimization in the high-dimensional configuration space of multi-fingered hands, differentiable grasp optimization methods have been developed. Liu~\textit{et~al.}~\cite{liu2021synthesizing} proposed a differentiable force closure estimator to synthesize stable grasps for hands with arbitrary structures, and Wang~\textit{et~al.}~\cite{wang2022dexgraspnet} extended this estimator to build a large-scale dexterous grasp dataset. Other methods have used analytical grasp stability objectives~\cite{li2023frogger, zurbrugg2025graspqp}, differentiable simulation~\cite{turpin2022graspd, turpin2023fastgraspd}, and compliant contact modeling~\cite{chen2024springgrasp}. Recent studies have further extended grasp optimization to task-oriented grasp synthesis~\cite{chen2023task}, large-scale grasp generation~\cite{chen2024bodex}, and diverse grasp types~\cite{chen2025dexonomy}.

Learning-based methods are trained on grasp datasets to predict dexterous grasp poses from object observations~\cite{liu2020deep, xu2024dexterous, xu2023unidexgrasp}. Recent generative models, particularly diffusion models, can generate diverse and physically plausible grasp poses~\cite{weng2024dexdiffuser, zhong2025dexgrasp, zhang2024dexgraspnet, wu2026diffmorphgrasp}. Learning-based grasping policies have also been developed to improve grasp execution across diverse objects~\cite{xu2023unidexgrasp, wan2023unidexgrasp++}. To generalize across different hand embodiments, Li~\textit{et~al.}~\cite{li2023gendexgrasp} used contact maps as a hand-agnostic intermediate representation for grasp generation. Wei~\textit{et~al.}~\cite{wei2024dro} represented a grasp by the distances between points on the hand and the object, and Fei~\textit{et~al.}~\cite{fei2025t} modeled the spatial transformations between the hand links and the object with a graph diffusion model. Wu~\textit{et~al.}~\cite{wu2025cedex} generated human-like contact representations and aligned them with different robot hands to synthesize cross-embodiment grasps at scale.

Despite these advances, grasp poses generated from pre-contact object observations may not match the actual hand-object contacts formed during execution because of perception errors and object motion. CR-Grasp complements these grasp generation methods by refining their grasp poses with physical contact feedback during execution.

\subsection{Contact-Based Grasp Refinement}

Although visual feedback enables closed-loop grasping~\cite{morrison2018closing}, the hand may occlude the object and the contact regions during grasp execution. Contact feedback provides additional information about the physical hand-object interaction, which can be used for grasp refinement \cite{wu2025convitac, wu2025vitacgen}. Contact-reactive grasping methods adapt grasp execution to uncertainties in object geometry and pose by adjusting finger motions or grasping forces according to contact feedback~\cite{hsiao2010contact-reactive, romano2011human, wei2025omnidexgrasp}. Force-regulation methods formulate grasp stabilization as an optimization problem over contact forces~\cite{buss1996dextrous, kim2026realtime, ke2026tacdexgrasp}. However, these methods adjust finger motions or contact forces rather than optimizing the grasp pose to improve contact distribution and grasp stability.

Learning-based refinement methods adjust grasp poses from contact observations through deep learning~\cite{calandra2018more, wang2025tacrefinenet} and reinforcement learning~\cite{wu2019mat}. However, transferring the learned refinement policies to different dexterous hands or sensor layouts requires additional data collection and training. Training-free grasp adjustment has also been explored through contact-based servoing. Liu~\textit{et~al.}~\cite{liu2022multi} coordinated palm and finger motions through tactile servoing to achieve desired contact features. Lee~\textit{et~al.}~\cite{lee2025high} derived fingertip motions from the gradient of a contact-based grasp stability objective. Nonetheless, these methods rely on desired contact features or focus on two-finger antipodal grasps.

In contrast, CR-Grasp combines binary contact observations across the fingers and palm with hand forward kinematics, enabling gradient-based optimization of the wrist pose and finger joint angles without requiring predefined contact features or contact force measurements. CR-Grasp iteratively refines visually planned grasps during execution and can be applied to different grasp planners and dexterous hands without additional training.

\begin{figure}[!t]
\centering
\includegraphics[width=\linewidth]{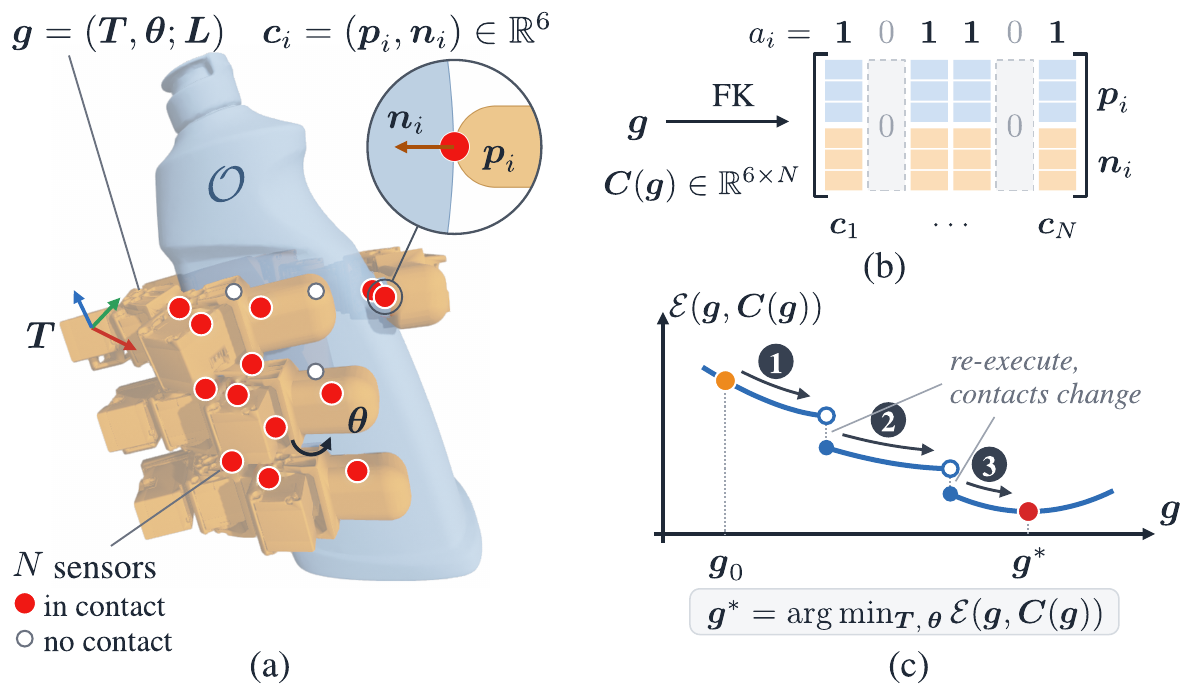}
\caption{Problem formulation for contact-based grasp optimization. (a) A dexterous hand $\mathcal{H}$ with $N$ binary contact sensors grasps an object $\mathcal{O}$. The grasp configuration $\boldsymbol{g}=(\boldsymbol{T},\boldsymbol{\theta};\boldsymbol{L})$ consists of the wrist pose $\boldsymbol{T}$, the finger joint angles $\boldsymbol{\theta}$, and the fixed kinematic parameters $\boldsymbol{L}$ of the hand. The inset shows the contact vector $\boldsymbol{c}_i=(\boldsymbol{p}_i,\boldsymbol{n}_i)$ of a sensor in contact, with position $\boldsymbol{p}_i$ and normal $\boldsymbol{n}_i$. (b) Forward kinematics (FK) gives the position and normal of each sensor, and the binary contact readings $a_i$ set the columns of sensors not in contact to zero, forming the contact matrix $\boldsymbol{C}(\boldsymbol{g})\in\mathbb{R}^{6\times N}$. (c) The objective $\mathcal{E}(\boldsymbol{g},\boldsymbol{C}(\boldsymbol{g}))$ changes discontinuously as contacts are established or lost. Starting from the initial grasp $\boldsymbol{g}_0$, each refinement iteration (arrows 1, 2, and 3) fixes the contact readings and decreases $\mathcal{E}$ by gradient-based optimization within a continuous segment. Re-executing the grasp updates the contacts and moves the optimization to the next segment until the refined grasp $\boldsymbol{g}^*$ is reached.}
\label{fig:problem}
\end{figure}

\section{Problem Setup and Formulation}
\label{sec:problem}
We consider a dexterous grasping scenario in which a multi-fingered hand $\mathcal{H}$ grasps an object $\mathcal{O}$, as shown in Fig.~\ref{fig:problem}(a). The hand is equipped with $N$ binary contact sensors distributed across its phalanges and palm ($N=16$ for the LEAP Hand~\cite{shaw2023leaphand}). We assume that each sensor is rigidly mounted on a known hand link and that its position and surface normal are calibrated in the local frame of the link. A grasp configuration is parameterized as $\boldsymbol{g} = (\boldsymbol{T}, \boldsymbol{\theta}; \boldsymbol{L})$, where $\boldsymbol{T} \in SE(3)$ is the wrist pose, $\boldsymbol{\theta} \in \mathbb{R}^{d}$ contains the angles of the $d$ finger joints, and $\boldsymbol{L} \in \mathbb{R}^{d_l}$ contains the kinematic parameters of the hand, such as its link lengths and joint axes, which remain fixed for a given hand.

Under a grasp $\boldsymbol{g}$, each sensor $i\in\{1,\ldots,N\}$ provides a binary contact reading $a_i\in\{0,1\}$, where $a_i=1$ indicates that the sensor is in contact with the object. The number of sensors in contact is $N_c=\sum_{i=1}^{N}a_i\leq N$. We represent the contact observation as a fixed-size contact matrix $\boldsymbol{C}(\boldsymbol{g})\in\mathbb{R}^{6\times N}$, as shown in Fig.~\ref{fig:problem}(b). Its $i$-th column is the zero vector $\boldsymbol{0}$ if $a_i=0$. Otherwise, it is the contact vector $\boldsymbol{c}_i=(\boldsymbol{p}_i,\boldsymbol{n}_i)\in\mathbb{R}^{6}$, where $\boldsymbol{p}_i$ and $\boldsymbol{n}_i$ are the position and normal of sensor $i$ computed through forward kinematics.

Given an initial grasp $\boldsymbol{g}_0$ from an upstream planner, our goal is to refine it toward a more stable grasp using the contacts observed during execution. Because $\boldsymbol{g}_0$ is computed from a pre-contact visual estimate of the object, the contacts formed during execution may differ from those expected by the planner. We therefore use the observed contact matrix $\boldsymbol{C}(\boldsymbol{g})$ as physical feedback for grasp refinement.

We formulate grasp refinement as the optimization problem
\begin{equation} \label{eq:refinement_objective}
    (\boldsymbol{T}^{*}, \boldsymbol{\theta}^{*})
    =
    \arg\min_{\boldsymbol{T},\,\boldsymbol{\theta}}
    \mathcal{E}\bigl(\boldsymbol{g},\boldsymbol{C}(\boldsymbol{g})\bigr),
\end{equation}
where $\mathcal{E}$ is the refinement objective defined in~\eqref{eq:online_loss}, which evaluates the grasp configuration $\boldsymbol{g}$ using the contact matrix $\boldsymbol{C}(\boldsymbol{g})$. For brevity, we write it as $\mathcal{E}(\boldsymbol{g})$ in the following. Only the wrist pose $\boldsymbol{T}$ and the finger joint angles $\boldsymbol{\theta}$ are optimized. Problem~\eqref{eq:refinement_objective} is solved iteratively during execution (Sec.~\ref{sec:closed_loop}), and the grasp used to lift the object is the refined grasp $\boldsymbol{g}^{*}$. The kinematic parameters $\boldsymbol{L}$ are kept explicit in $\boldsymbol{g}$ to separate the properties of the hand from the optimized variables. Since $\boldsymbol{L}$ determines the forward kinematics that places each sensor, applying CR-Grasp to a different hand only requires replacing $\boldsymbol{L}$ and the calibrated sensor positions and normals, while the objective remains unchanged (Sec.~\ref{sec:exp_hands}).

The main challenge in solving~\eqref{eq:refinement_objective} is that the binary contact readings $a_i$ change discretely with the grasp configuration, as illustrated in Fig.~\ref{fig:problem}(c). As a result, $\boldsymbol{C}(\boldsymbol{g})$ changes discontinuously when contacts are established or lost, making $\mathcal{E}$ discontinuous in $\boldsymbol{g}$. To address this, we fix the observed contact readings $a_i$ within each refinement iteration and update them after each grasp execution. With the readings fixed, the positions and normals in $\boldsymbol{C}(\boldsymbol{g})$ are differentiable functions of $\boldsymbol{T}$ and $\boldsymbol{\theta}$ through forward kinematics, and $\mathcal{E}$ can be minimized with gradient-based optimization, as detailed in Sec.~\ref{sec:contact_model}.

\section{Methodology}
\label{sec:method}

\subsection{Overview}
\label{sec:overview}

\begin{figure*}[!t]
    \centering
    \includegraphics[width=\linewidth]{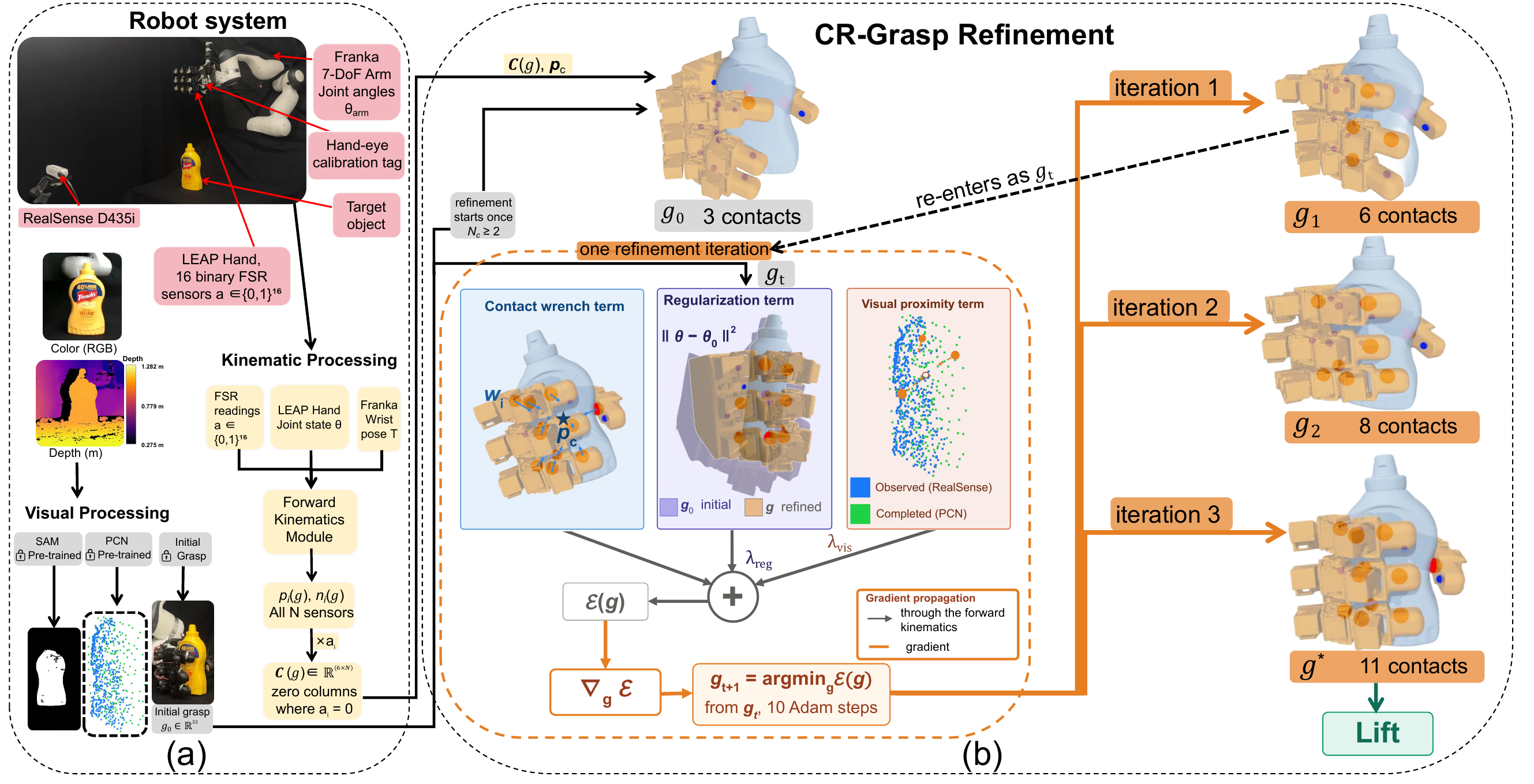}
    \caption{Overview of the proposed CR-Grasp framework. (a) Robot system. SAM~\cite{kirillov2023sam} segments the target object in the RGB-D observation, and PCN~\cite{yuan2018pcn} completes its partial point cloud into $\mathcal{O}$, from which an upstream planner generates the initial grasp $\boldsymbol{g}_0$. Forward kinematics computes the positions and normals of all $N$ sensors from $\boldsymbol{T}$ and $\boldsymbol{\theta}$, which form the contact matrix $\boldsymbol{C}(\boldsymbol{g})$ together with the binary contact readings $a_i$. The contact grasp center $\boldsymbol{p}_c$ is then estimated from $\boldsymbol{C}(\boldsymbol{g})$. (b) CR-Grasp refinement. In each iteration, $\boldsymbol{g}_{t+1}$ is obtained from the measured configuration of $\boldsymbol{g}_t$ with 10 Adam steps~\cite{kingma2014adam} on the objective $\mathcal{E}$, which combines a contact wrench term about $\boldsymbol{p}_c$, a regularization term toward the finger joint angles of $\boldsymbol{g}_0$, and a visual proximity term toward $\mathcal{O}$. The binary contact readings are held fixed within each iteration and updated after grasp execution, enabling iterative grasp refinement to improve contact distribution and grasp stability. In this example, the number of contacts increases from 3 to 6, 8, and 11 over three iterations before the object is lifted.}
    \label{fig:pipeline}
\end{figure*}

As shown in Fig.~\ref{fig:pipeline}, CR-Grasp refines an initial grasp $\boldsymbol{g}_0$ from an upstream planner using the binary contact readings of the hand. Once contact is established, forward kinematics gives the positions and normals of the sensors from the robot state, which form the contact matrix $\boldsymbol{C}(\boldsymbol{g})$. CR-Grasp then estimates the contact grasp center from the observed contacts and optimizes the wrist pose and finger joint angles. The optimized grasp is executed, and the updated contact readings are used in the next refinement iteration until the refined grasp $\boldsymbol{g}^{*}$ is obtained.

The refinement objective builds on the force-closure conditions. Unlike conventional force-closure optimization, which assumes a known object model and predefined contacts and is performed before execution, CR-Grasp optimizes the grasp online using the contacts observed during execution. The differentiable contact optimizer consists of the contact modeling (Sec.~\ref{sec:contact_model}) and the refinement objective (Sec.~\ref{sec:objective}), and the closed-loop grasping system that integrates the optimizer is described in Sec.~\ref{sec:closed_loop}.

\subsection{Contact Modeling}
\label{sec:contact_model}

We construct the contact matrix $\boldsymbol{C}(\boldsymbol{g})\in\mathbb{R}^{6\times N}$ by combining the binary contact readings with the forward kinematics of the hand. Each sensor $i\in\{1,\ldots,N\}$ is mounted on the hand link $\ell(i)$, and its calibrated position $\boldsymbol{p}_i^{\mathrm{loc}}$ and outward surface normal $\boldsymbol{n}_i^{\mathrm{loc}}$ in the local frame of $\ell(i)$ are known and fixed. All quantities without the superscript $\mathrm{loc}$ are expressed in the world frame, which coincides with the robot base frame. Given a grasp configuration $\boldsymbol{g}$, forward kinematics gives the world-frame pose of link $\ell(i)$ as
\begin{equation} \label{eq:fk}
    \boldsymbol{T}_{\ell(i)}(\boldsymbol{g}) = \text{FK}_{\ell(i)}(\boldsymbol{g}) \in SE(3),
\end{equation}
whose rotation and translation are denoted by $\boldsymbol{R}_{\ell(i)}(\boldsymbol{g})$ and $\boldsymbol{t}_{\ell(i)}(\boldsymbol{g})$. The position and outward normal of sensor $i$ in the world frame are then given by
\begin{equation} \label{eq:world_sensor_vector}
\begin{aligned}
    \boldsymbol{p}_i(\boldsymbol{g})
    &=
    \boldsymbol{R}_{\ell(i)}(\boldsymbol{g})\boldsymbol{p}_i^{\mathrm{loc}}
    + \boldsymbol{t}_{\ell(i)}(\boldsymbol{g}), \\
    \boldsymbol{n}_i(\boldsymbol{g})
    &=
    \boldsymbol{R}_{\ell(i)}(\boldsymbol{g})\boldsymbol{n}_i^{\mathrm{loc}}.
\end{aligned}
\end{equation}
For a sensor in contact, we take its position and outward normal as the contact point and the contact normal. The contact vector of sensor $i$ is defined as
\begin{equation} \label{eq:observed_contact_vector}
    \boldsymbol{c}_i(\boldsymbol{g})
    =
    a_i
    \begin{bmatrix}
        \boldsymbol{p}_i(\boldsymbol{g}) \\
        \boldsymbol{n}_i(\boldsymbol{g})
    \end{bmatrix},
\end{equation}
where $a_i\in\{0,1\}$ is the binary contact reading of sensor $i$, so that $\boldsymbol{c}_i(\boldsymbol{g})=\boldsymbol{0}$ when the sensor is not in contact. Stacking the contact vectors of all $N$ sensors gives
\begin{equation} \label{eq:global_sensor_matrix}
    \boldsymbol{C}(\boldsymbol{g})
    =
    [\boldsymbol{c}_1(\boldsymbol{g}),\ldots,
    \boldsymbol{c}_N(\boldsymbol{g})]
    \in \mathbb{R}^{6\times N}.
\end{equation}

Since each sensor is rigidly attached to a hand link, its position and normal are obtained by composing the rigid transformations along the kinematic chain, which are differentiable with respect to the wrist pose $\boldsymbol{T}$ and the finger joint angles $\boldsymbol{\theta}$. With the binary contact readings $a_i$ fixed within each refinement iteration, the contact matrix $\boldsymbol{C}(\boldsymbol{g})$ is therefore a differentiable function of $\boldsymbol{T}$ and $\boldsymbol{\theta}$. Gradients of the refinement objective can then be propagated through forward kinematics without differentiating the binary readings.

\subsection{Refinement Objective}
\label{sec:objective}
Given the contact matrix $\boldsymbol{C}(\boldsymbol{g})$, we formulate the refinement objective to improve contact distribution and grasp stability. We first estimate the contact grasp center as the reference point for contact torques (Sec.~\ref{sec:center}), then define the contact wrench term (Sec.~\ref{sec:dco}), and finally combine it with the regularization and visual proximity terms (Sec.~\ref{sec:online_loss}).

\subsubsection{Contact Grasp Center Estimation}
\label{sec:center}

Grasp stability depends on both the contact forces and the contact torques~\cite{liu2021synthesizing}. While the forces are independent of the reference point, the torques depend on the point about which they are computed~\cite{borst2004grasp}. Conventional grasp optimization methods often use the center of the object point cloud as this reference point~\cite{liu2021synthesizing}. However, this center is not reliable in our setting. Partial and occluded observations bias it toward the observed surface, and calibration errors and object motion after the initial observation shift it away from the true object location. We therefore estimate the reference point from the observed contacts. For each sensor in contact, the position $\boldsymbol{p}_i$ and the outward normal $\boldsymbol{n}_i$ define a line through $\boldsymbol{p}_i$ along $\boldsymbol{n}_i$. We define the contact grasp center $\boldsymbol{p}_c$ as the point with the smallest sum of squared distances to these contact normal lines,
\begin{equation} \label{eq:contact_grasp_center}
    \boldsymbol{p}_{c}
    =
    \arg\min_{\boldsymbol{x}\in\mathbb{R}^{3}}
    \sum_{i=1}^{N}
    a_i
    \left\|
    \left(
    \boldsymbol{I}
    -
    \boldsymbol{n}_i\boldsymbol{n}_i^{\top}
    \right)
    (\boldsymbol{x}-\boldsymbol{p}_i)
    \right\|_2^2,
\end{equation}
where $\boldsymbol{x}$ is a candidate reference point. The matrix $\boldsymbol{I}-\boldsymbol{n}_i\boldsymbol{n}_i^{\top}$ projects $\boldsymbol{x}-\boldsymbol{p}_i$ onto the plane perpendicular to $\boldsymbol{n}_i$, and the norm of the projected vector is the distance from $\boldsymbol{x}$ to the normal line of sensor $i$. The solution is unique when at least two sensors in contact have non-parallel normals. The center $\boldsymbol{p}_c$ is recomputed at each gradient step, with gradients propagated through it.

\subsubsection{Contact Wrench Term}
\label{sec:dco}

With $\boldsymbol{p}_c$ as the reference point, we represent the effect of each contact by a force-torque wrench. Since the binary contact sensors do not measure force magnitude, we use the contact normal $\boldsymbol{n}_i$ as the unit force direction. The wrench contributed by sensor $i$ is defined as
\begin{equation} \label{eq:contact_wrench}
    \boldsymbol{w}_i(\boldsymbol{g})
    =
    a_i
    \begin{bmatrix}
        \boldsymbol{n}_i \\
        \frac{1}{\rho}(\boldsymbol{p}_i-\boldsymbol{p}_{c}) \times
        \boldsymbol{n}_i
    \end{bmatrix}
    \in \mathbb{R}^{6},
\end{equation}
where the upper three components are the force direction and the lower three components are the torque about $\boldsymbol{p}_c$. The torque is divided by a fixed length $\rho$ on the order of the object size, which makes it unitless and sets the relative weight of forces and torques~\cite{roa2015grasp}.

Friction allows a contact force to deviate from the contact normal. We therefore model each contact as a point contact with friction~\cite{murray1994mathematical}, where a contact force $\boldsymbol{f}_i\in\mathbb{R}^{3}$ generates the wrench $\boldsymbol{G}_i\boldsymbol{f}_i$. Stacking the blocks of all $N$ sensors gives the grasp matrix
\begin{equation} \label{eq:contact_wrench_matrix}
\begin{aligned}
    \boldsymbol{G}_i(\boldsymbol{g})
    &=
    a_i
    \begin{bmatrix}
        \boldsymbol{I} \\
        \frac{1}{\rho}[\boldsymbol{p}_i-\boldsymbol{p}_{c}]_{\times}
    \end{bmatrix}
    \in \mathbb{R}^{6\times 3},
    \\
    \boldsymbol{G}(\boldsymbol{g})
    &=
    [\boldsymbol{G}_1(\boldsymbol{g}),\ldots,
    \boldsymbol{G}_N(\boldsymbol{g})]
    \in \mathbb{R}^{6\times 3N},
\end{aligned}
\end{equation}
where $[\cdot]_{\times}$ denotes the skew-symmetric matrix of the cross product. The wrench in~\eqref{eq:contact_wrench} is the unit normal force mapped through this matrix, i.e., $\boldsymbol{w}_i=\boldsymbol{G}_i\boldsymbol{n}_i$.

Instead of regulating the force of each contact, we evaluate the combined wrench of all contacts and optimize the grasp configuration. The contact wrench term $\mathcal{E}_{\mathrm{con}}$ is designed to encourage two properties. First, the unit normal forces should be balanced. Second, the contacts should support wrenches in all force and torque directions. Accordingly, we define
\begin{equation} \label{eq:dico_energy}
    \mathcal{E}_{\mathrm{con}}(\boldsymbol{g})
    =
    \left\|
    \sum_{i=1}^{N}\boldsymbol{w}_i(\boldsymbol{g})
    \right\|_2^2
    -
    \log\left(
    \sigma_{\min}(\boldsymbol{G}(\boldsymbol{g}))+\epsilon
    \right),
\end{equation}
where $\epsilon$ is a small constant for numerical stability. The first term is the squared norm of the net wrench of the unit normal forces, which encourages force and torque balance among the contacts. The second term maximizes the smallest singular value $\sigma_{\min}$ of the grasp matrix, which measures how well the contacts can generate wrenches in their weakest direction~\cite{roa2015grasp}, and therefore encourages a wider contact distribution around $\boldsymbol{p}_c$. The grasp matrix has full row rank, i.e., $\sigma_{\min}>0$, only when at least three contacts are not collinear. With two contacts or collinear contacts, $\sigma_{\min}=0$ and the second term stays constant at $-\log\epsilon$.

The two terms follow the force-closure conditions for point contacts with friction, namely a full-row-rank grasp matrix and the existence of contact forces with zero net wrench that lie strictly inside the friction cones~\cite{murray1994mathematical}. The second term addresses the rank condition. When the first term is zero, the unit normal forces have zero net wrench and lie on the axes of the friction cones, which places them strictly inside the cones. A grasp with a zero first term and $\sigma_{\min}>0$ is therefore in force closure for any positive friction coefficient, without explicitly modeling the friction cones.

\subsubsection{Overall Objective}
\label{sec:online_loss}

We combine the contact wrench term with a regularization term and a visual proximity term to formulate the overall refinement objective as
\begin{equation} \label{eq:online_loss}
    \mathcal{E}(\boldsymbol{g}) = 
    \mathcal{E}_{\mathrm{con}}(\boldsymbol{g}) 
    + \lambda_{\mathrm{reg}}\mathcal{E}_{\mathrm{reg}}(\boldsymbol{g},\boldsymbol{g}_0) 
    + \lambda_{\mathrm{vis}}\mathcal{E}_{\mathrm{vis}}(\boldsymbol{g},\mathcal{O}),
\end{equation}
where $\lambda_{\mathrm{reg}}$ and $\lambda_{\mathrm{vis}}$ are the weights of the regularization and visual proximity terms.

The regularization term limits the deviation of the finger joint angles from those of the initial grasp $\boldsymbol{g}_0$. It is defined as
\begin{equation} \label{eq:reg_energy}
    \mathcal{E}_{\mathrm{reg}}(\boldsymbol{g},\boldsymbol{g}_0) 
    = \left\|\boldsymbol{\theta}-\boldsymbol{\theta}_0\right\|_2^2,
\end{equation}
where $\boldsymbol{\theta}_0$ denotes the finger joint angles of $\boldsymbol{g}_0$.

The visual proximity term encourages the hand to remain close to the initially observed object. It is defined as
\begin{equation} \label{eq:vis_energy}
    \mathcal{E}_{\mathrm{vis}}(\boldsymbol{g}, \mathcal{O}) 
    = \sum_{i=1}^{N} \min_{\hat{\boldsymbol{p}} \in \mathcal{O}} 
    \left\|\boldsymbol{p}_i - \hat{\boldsymbol{p}}\right\|_2^2,
\end{equation}
which penalizes the squared distance between each sensor and its nearest point in the object point cloud $\mathcal{O}$. Unlike the contact wrench term, which involves only the sensors in contact, this term includes all $N$ sensors, drawing those not yet in contact toward the object surface and favoring new contacts when the optimized grasp is executed. Since $\mathcal{O}$ may become inaccurate during execution, we assign a small weight to this term.

\subsection{Closed-Loop Grasp Refinement}
\label{sec:closed_loop}

To exploit the contacts observed after each execution, CR-Grasp refines the grasp in a closed loop that alternates between optimization and execution, as summarized in Alg.~\ref{alg:grasp_dico}. After the initial grasp $\boldsymbol{g}_0$ is executed, refinement starts when the number of sensors in contact $N_c$ is at least two. At each refinement iteration $t$, we fix the current binary contact readings and jointly optimize the wrist pose and finger joint angles by minimizing the overall objective in~\eqref{eq:online_loss}. The optimization starts from the configuration $\tilde{\boldsymbol{g}}_t$ measured after executing $\boldsymbol{g}_t$ and yields the optimized grasp $\boldsymbol{g}_{t+1}$.

The hand then regrasps the object by opening the fingers, retreating a short distance, and executing $\boldsymbol{g}_{t+1}$, with each finger closing until contact is detected.
In the confined-space experiment of Sec.~\ref{sec:confined}, opening and retreating are disabled, and the hand executes $\boldsymbol{g}_{t+1}$ while maintaining contact with the object. The objective $\mathcal{E}(\tilde{\boldsymbol{g}}_{t+1})$ of the executed grasp is evaluated with its own contact readings. If it falls below the termination threshold $\mathcal{E}_{\mathrm{exit}}$, refinement terminates. Otherwise, the updated contact readings and the measured configuration $\tilde{\boldsymbol{g}}_{t+1}$ are used in the next iteration, allowing the optimization to adapt to the new hand-object contacts. Refinement also terminates when the maximum number of iterations $K$ is reached. In both cases, the measured configuration of the last executed grasp is taken as the refined grasp $\boldsymbol{g}^{*}$ for lifting the object.

\begin{algorithm}[t]
\caption{Closed-Loop Grasp Refinement of CR-Grasp}
\label{alg:grasp_dico}
\begin{algorithmic}[1]
\Require Initial grasp $\boldsymbol{g}_0$, object point cloud $\mathcal{O}$, maximum number of iterations $K{=}3$, termination threshold $\mathcal{E}_{\mathrm{exit}}{=}1.0$
\Ensure Refined grasp $\boldsymbol{g}^{*}$ or failure

\State Execute $\boldsymbol{g}_0$, with each finger closing until contact
\State Read $a_i$ and the measured configuration $\tilde{\boldsymbol{g}}_0$
\State $N_c \gets \sum_{i=1}^{N} a_i$
\If{$N_c < 2$}
    \State \Return failure
\EndIf

\For{$t=0,\ldots,K-1$}
    \State Fix $a_i$ and compute $\boldsymbol{C}(\tilde{\boldsymbol{g}}_t)$ by forward kinematics
    \State Minimize $\mathcal{E}$ over $(\boldsymbol{T},\boldsymbol{\theta})$ from $\tilde{\boldsymbol{g}}_t$ with 10 Adam steps
    \State $\boldsymbol{g}_{t+1} \gets$ optimized grasp
    \State Open the fingers and retreat a short distance
    \State Execute $\boldsymbol{g}_{t+1}$, with each finger closing until contact
    \State Refresh $a_i$ and the measured configuration $\tilde{\boldsymbol{g}}_{t+1}$
    \State $\boldsymbol{g}^{*} \gets \tilde{\boldsymbol{g}}_{t+1}$
    \If{$\mathcal{E}(\tilde{\boldsymbol{g}}_{t+1}) < \mathcal{E}_{\mathrm{exit}}$}
        \State \textbf{break}
    \EndIf
\EndFor

\State Lift with $\boldsymbol{g}^{*}$
\State \Return $\boldsymbol{g}^{*}$
\end{algorithmic}
\end{algorithm}

\begin{figure}[!t]
    \centering
    \includegraphics[width=\linewidth]{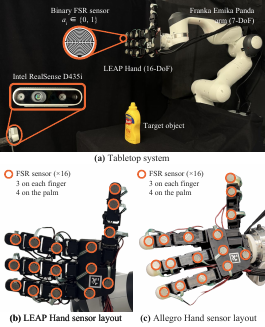}
    \vspace{-1em}
    \caption{Experimental setup. (a) The tabletop robot system consists of a 7-DoF Franka Emika Panda arm, a 16-DoF LEAP Hand, and an eye-to-hand Intel RealSense D435i RGB-D camera, which observes the object once before grasping. (b) and (c) Sensor layouts of the LEAP Hand and the Allegro Hand, respectively. Each hand is equipped with 16 binary contact sensors based on force-sensing resistors (FSRs), three on each finger and four on the palm.}
    \label{fig:setup}
\end{figure}

\begin{figure}[!t]
    \centering
    \includegraphics[width=\linewidth]{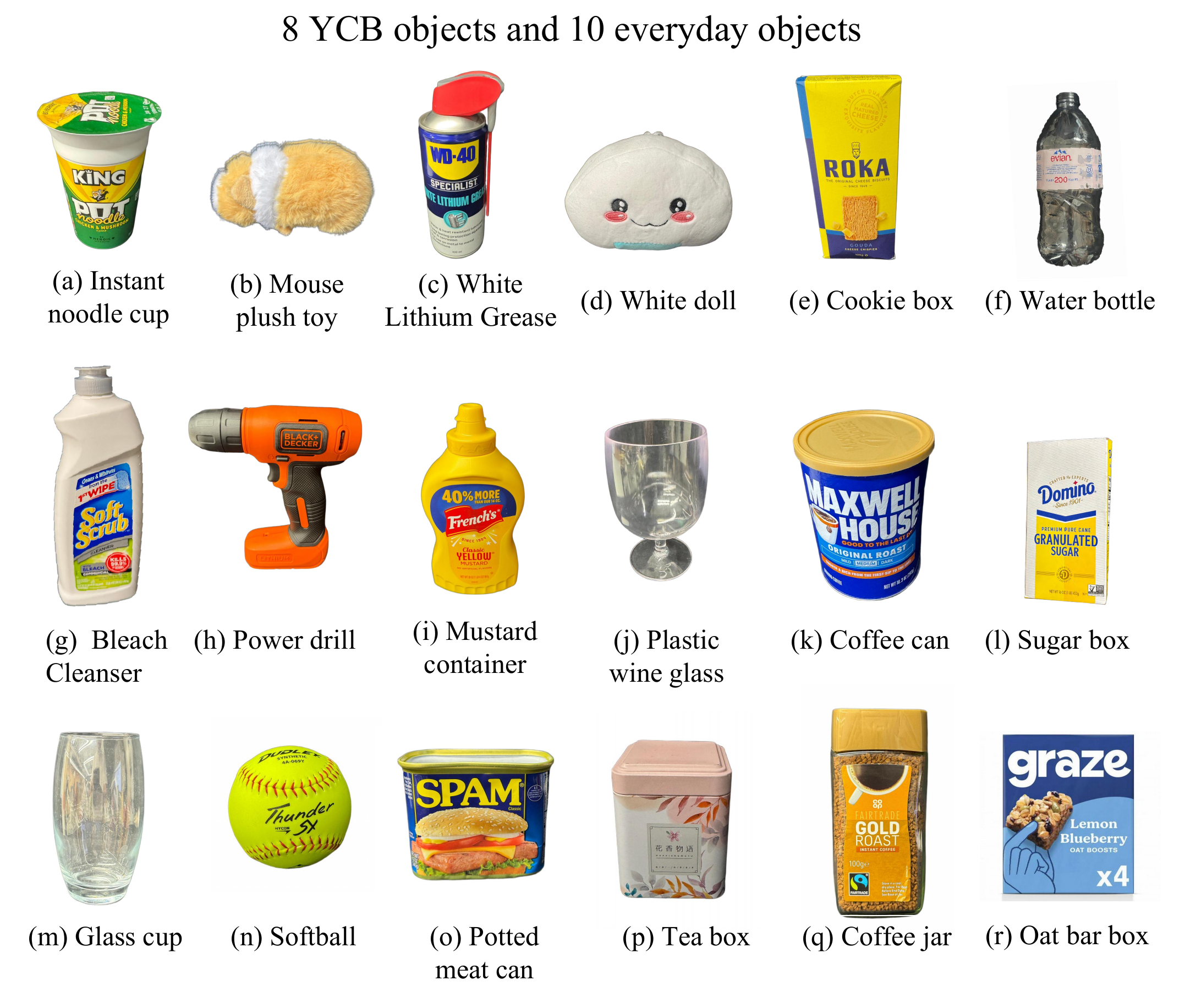}
    \vspace{-1em}
    \caption{Objects used in the experiments. The object set includes ten everyday objects, (a)--(f), (m), and (p)--(r), and eight YCB objects~\cite{calli2015ycb}, (g)--(l), (n), and (o). Objects (a)--(e) and (g)--(k) are used in the grasping experiments with the LEAP Hand, (f) and (l) in the deformable-object experiment, (n), (p), and (r) in the confined-space experiment, and (b), (c), (h)--(j), and (m)--(q) in the experiments with the Allegro Hand.}
    \vspace{-1.0em}
    \label{fig:objects}
\end{figure}

\section{Experiments}
\label{sec:experiments}
In this section, we evaluate CR-Grasp through a series of real-robot experiments from four aspects. First, we compare it with open-loop execution and a force-regulation baseline that uses the same sensing (Sec.~\ref{sec:overall}). Second, we evaluate its robustness in three challenging scenarios, namely in-process object disturbances (Sec.~\ref{sec:robustness}), deformable objects (Sec.~\ref{sec:deformable}), and confined spaces (Sec.~\ref{sec:confined}). Third, we evaluate its generalization across grasp planners (Sec.~\ref{sec:exp_generality}) and dexterous hands (Sec.~\ref{sec:exp_hands}). Finally, we analyze the contribution of each component through ablation studies (Sec.~\ref{sec:ablation}) and examine the failure cases (Sec.~\ref{sec:failure}).

\subsection{Experimental Setup}
\label{sec:exp_setup}

\textbf{Hardware and implementation.}
All experiments were conducted on the tabletop system shown in Fig.~\ref{fig:setup}(a), which consists of a 7-DoF Franka Emika Panda arm, a 16-DoF LEAP Hand~\cite{shaw2023leaphand}, and an eye-to-hand Intel RealSense D435i RGB-D camera. The LEAP Hand is equipped with 16 binary contact sensors based on force-sensing resistors (FSRs), distributed across the fingers and palm (Fig.~\ref{fig:setup}(b)). To evaluate generalization across dexterous hands, we additionally used an Allegro Hand with the same sensor layout, mounted on the same arm (Fig.~\ref{fig:setup}(c)). The camera was calibrated to the robot base frame using a fiducial marker on each hand.

CR-Grasp is implemented in PyTorch with automatic differentiation through the forward kinematics of the hand. The wrist orientation is parameterized by intrinsic XYZ Euler angles. We used Adam~\cite{kingma2014adam} with a learning rate of $2\times10^{-2}$ and 10 gradient steps per refinement iteration. In all experiments, we set $\lambda_{\mathrm{reg}}=0.5$, $\lambda_{\mathrm{vis}}=0.05$, $\epsilon=10^{-3}$, and $\rho=0.1$~m.

\textbf{Objects and evaluation protocol.}
As shown in Fig.~\ref{fig:objects}, we used 18 objects, including ten everyday objects and eight YCB objects~\cite{calli2015ycb}. Objects (a)--(e) and (g)--(k) were used in the grasping experiments with the LEAP Hand. The deformable-object experiment (Sec.~\ref{sec:deformable}) used objects (f) and (l), and the confined-space experiment (Sec.~\ref{sec:confined}) used objects (n), (p), and (r). The cross-hand generalization experiment (Sec.~\ref{sec:exp_hands}) used five new objects, (m)--(q), together with five objects from the LEAP Hand experiments, (b), (c), (h), (i), and (j).

\begin{figure}[t]
    \centering
    \includegraphics[width=\linewidth]{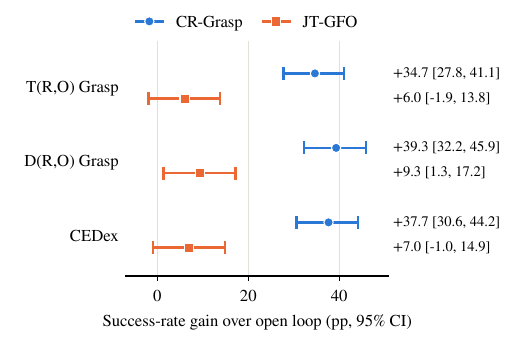}
    \caption{Improvements of CR-Grasp and JT-GFO in grasping success rate over open-loop execution with three upstream grasp planners. Results are pooled over the ten objects, with 300 trials for each method and planner. Markers indicate the improvements in percentage points, and error bars indicate the 95\% Newcombe confidence intervals~\cite{newcombe1998interval}.}
    \label{fig:forest}
\end{figure}

We used three upstream grasp planners, T(R,O) Grasp~\cite{fei2025t}, D(R,O) Grasp~\cite{wei2024dro}, and CEDex~\cite{wu2025cedex}. All three planners are compared in Table~\ref{tab:per_object} and Fig.~\ref{fig:forest}, and T(R,O) Grasp was used in all other experiments and analyses. Unless otherwise stated, we conducted 30 trials for each object and method, with randomized object positions and yaw angles within the workspace. A trial was considered successful if the robot lifted the object by 20~cm and held it stably for at least 3~s. For CR-Grasp, trials with fewer than two sensors in contact after the initial grasp were terminated without refinement and counted as failures.

We used the grasping success rate (SR) as the primary evaluation metric. To evaluate grasp quality, we computed the Ferrari--Canny metric $Q_1$~\cite{ferrari1992planning} offline by replaying the recorded grasp configurations in simulation and extracting contact points and normals from the object meshes. We used a friction coefficient of $\mu=0.5$ and approximated each friction cone with eight edges. CR-Grasp itself does not require a friction coefficient during refinement. We also report the number of sensors in contact $N_c$, measured while the grasp was held. Both $Q_1$ and $N_c$ were evaluated for the initial grasp $\boldsymbol{g}_0$ and the refined grasp $\boldsymbol{g}^{*}$. For the deformable-object experiment, we additionally report the deformation rate (DR), defined as the percentage of trials in which visible object deformation occurred during grasp execution.

\begin{figure*}[!t]
    \centering
    \vspace{0.6em}
    \includegraphics[width=\linewidth]{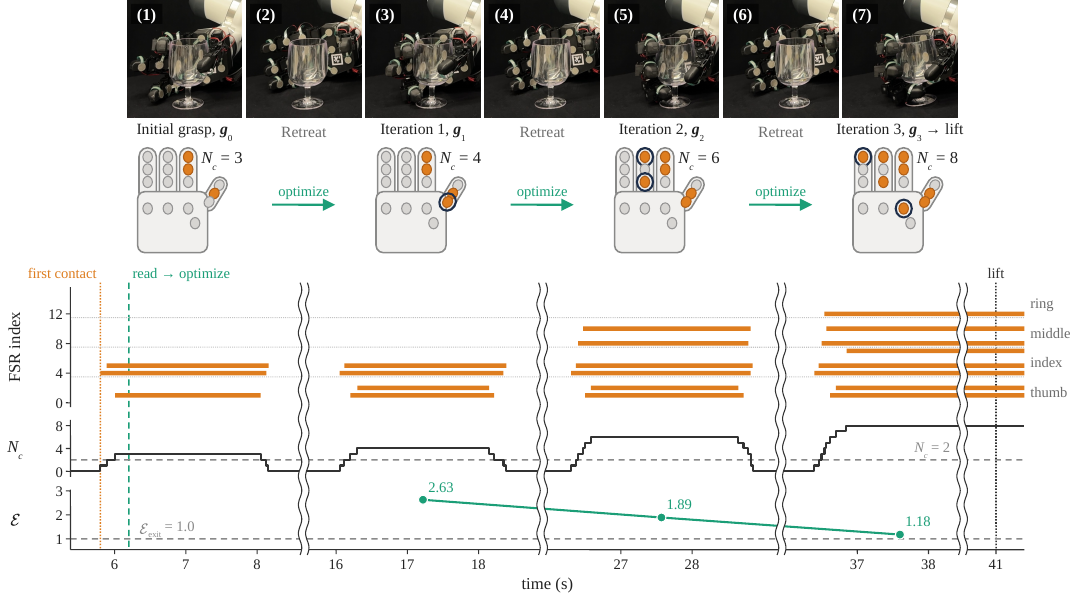}
    \vspace{-1.8em}
    \caption{Example of closed-loop grasp refinement on the plastic wine glass. (Top) The key frames show the initial grasp (1), the retreats (2), (4), and (6), and the three refinement iterations (3), (5), and (7), after which the object is lifted. (Middle) The contact map of each executed grasp shows the sensors in contact, with rings marking newly established contacts. (Bottom) The binary contact readings and $N_c$ are shown over time, together with the objective $\mathcal{E}$ after each refinement iteration. Over the three iterations, $N_c$ increases from 3 to 8 and $\mathcal{E}$ decreases from 2.63 to 1.18. The horizontal dashed lines indicate the minimum number of contacts for starting refinement ($N_c=2$) and the termination threshold ($\mathcal{E}_{\mathrm{exit}}=1.0$).}
    \vspace{-1.0em}
    \label{fig:anatomy}
\end{figure*}

\begin{table*}[t]
    \centering
    \vspace{0.6em}
    \caption{Grasping success rates (\%) on ten objects with three upstream grasp planners. Each planner is evaluated with open-loop execution, the JT-GFO baseline, and CR-Grasp. Improvements reported in the text are computed from the trial counts.}
    \label{tab:per_object}
    \vspace{-0.4em}
    \footnotesize
    \setlength{\tabcolsep}{4pt}
    \renewcommand{\arraystretch}{1.15}
    \begin{tabular}{ll|cccccccccc|c}
        \toprule
        \multirow{3}{*}{Planner} & \multirow{3}{*}{Method}
    & Instant    & Mouse     & White          & White & Cookie & Bleach   & Power & Mustard   & Plastic    & Coffee & \multirow{3}{*}{\textbf{Avg.}} \\
    & & noodle cup & plush toy & lithium grease & doll  & box    & cleanser & drill & container & wine glass & can    & \\
    & & (a)        & (b)       & (c)            & (d)   & (e)    & (g)      & (h)   & (i)       & (j)        & (k)    & \\
        \midrule
        \multirow{3}{*}{T(R,O) Grasp~\cite{fei2025t}}
        & Open-loop          & 56.7 & 56.7 & 66.7 & 53.3 & 56.7 & 43.3 & 43.3 & 43.3 & 60.0 & 60.0 & 54.0 \\
        & \xiangyurevision{w/ JT-GFO}  & \xiangyurevision{56.7} & \xiangyurevision{63.3} & \xiangyurevision{73.3} & \xiangyurevision{63.3} & \xiangyurevision{70.0} & \xiangyurevision{50.0} & \xiangyurevision{50.0} & \xiangyurevision{46.7} & \xiangyurevision{50.0} & \xiangyurevision{76.7} & \xiangyurevision{60.0} \\
        & \textbf{w/ CR-Grasp}   & \textbf{90.0} & \textbf{86.7} & \textbf{93.3} & \textbf{86.7} & \textbf{90.0} & \textbf{83.3} & \textbf{86.7} & \textbf{80.0} & \textbf{96.7} & \textbf{93.3} & \textbf{88.7} \\
        \midrule
        \multirow{3}{*}{D(R,O) Grasp~\cite{wei2024dro}}
        & Open-loop          & 46.7 & 53.3 & 60.0 & 53.3 & 56.7 & 36.7 & 43.3 & 33.3 & 36.7 & 53.3 & 47.3 \\
        & \xiangyurevision{w/ JT-GFO}  & \xiangyurevision{50.0} & \xiangyurevision{66.7} & \xiangyurevision{66.7} & \xiangyurevision{63.3} & \xiangyurevision{73.3} & \xiangyurevision{50.0} & \xiangyurevision{50.0} & \xiangyurevision{33.3} & \xiangyurevision{40.0} & \xiangyurevision{73.3} & \xiangyurevision{56.7} \\
        & \textbf{w/ CR-Grasp}   & \textbf{90.0} & \textbf{86.7} & \textbf{93.3} & \textbf{86.7} & \textbf{86.7} & \textbf{76.7} & \textbf{83.3} & \textbf{73.3} & \textbf{96.7} & \textbf{93.3} & \textbf{86.7} \\
        \midrule
        \multirow{3}{*}{CEDex~\cite{wu2025cedex}}
        & Open-loop          & 46.7 & 53.3 & 66.7 & 50.0 & 56.7 & 43.3 & 43.3 & 40.0 & 40.0 & 53.3 & 49.3 \\
        & \xiangyurevision{w/ JT-GFO}  & \xiangyurevision{46.7} & \xiangyurevision{63.3} & \xiangyurevision{76.7} & \xiangyurevision{60.0} & \xiangyurevision{70.0} & \xiangyurevision{43.3} & \xiangyurevision{40.0} & \xiangyurevision{46.7} & \xiangyurevision{43.3} & \xiangyurevision{73.3} & \xiangyurevision{56.3} \\
        & \textbf{w/ CR-Grasp}   & \textbf{90.0} & \textbf{86.7} & \textbf{93.3} & \textbf{83.3} & \textbf{86.7} & \textbf{80.0} & \textbf{83.3} & \textbf{80.0} & \textbf{96.7} & \textbf{90.0} & \textbf{87.0} \\
        \bottomrule
    \end{tabular}
    \vspace{-0.8em}
\end{table*}

\begin{figure*}[t]
    \centering
    \vspace{0.6em}
    \includegraphics[width=\linewidth]{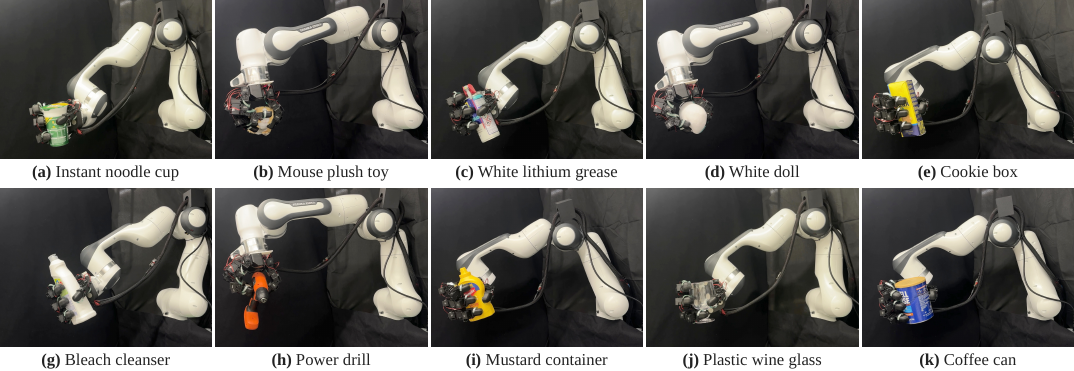}
    \caption{Successful grasps refined by CR-Grasp with the LEAP Hand on ten objects of different shapes and sizes. The top row shows five everyday objects and the bottom row shows five YCB objects, labeled as in Fig.~\ref{fig:objects}.}
    \vspace{-1.0em}
    \label{fig:grasp_finish}
\end{figure*}

\begin{figure}[t]
    \centering
    \vspace{0.6em}
    \includegraphics[width=\linewidth]{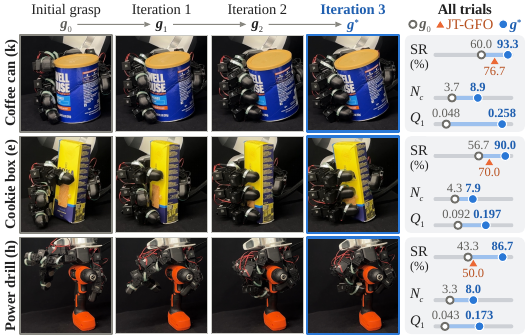}
    \vspace{-0.8em}
    \caption{Examples of closed-loop grasp refinement on the coffee can, the cookie box, and the power drill. (Left) Each row shows the initial grasp $\boldsymbol{g}_0$ and three refinement iterations, with the intermediate retreats omitted. (Right) The success rate (SR) of open-loop execution, JT-GFO, and CR-Grasp on the same object is shown together with $N_c$ and $Q_1$ of the initial and refined grasps. SR is computed over all trials, whereas $N_c$ and $Q_1$ are computed over the trials in which refinement starts.}
    \vspace{-1.0em}
    \label{fig:grasp_series}
\end{figure}

\subsection{Comparison with Baselines}
\label{sec:overall}

To evaluate the effectiveness of CR-Grasp, we compared it with two baselines that start from the same initial grasp $\boldsymbol{g}_0$. Open-loop execution (Open-loop) closes the fingers to the planned joint angles without using contact feedback. Jacobian-transpose grasping force optimization (JT-GFO) regulates the contact forces during execution.

\textbf{JT-GFO baseline.}
JT-GFO combines grasping force optimization~\cite{buss1996dextrous} with Jacobian-transpose torque control~\cite{wimbock2012comparison, pfanne2020object, kim2026realtime}.
To ensure a fair comparison, JT-GFO uses the same binary contact sensors as CR-Grasp and the same finger closure, in which each finger closes until contact is detected.
JT-GFO therefore includes the contact-reactive closing of~\cite{romano2011human, dollar2010highly, hsiao2010contact-reactive} as its first stage.
Instead of optimizing the grasp pose, JT-GFO regulates the contact forces after the initial grasp is executed and continues the regulation during lifting.

At each control cycle, the contact positions and normals are obtained from the binary contact readings and the forward kinematics of the hand.
Since the object geometry is unknown during execution, we follow~\cite{wimbock2012comparison} and construct a virtual object frame whose origin $\boldsymbol{x}_v$ is the centroid of the contact positions.
Its relative orientation $\boldsymbol{R}_v$ is estimated by registering the current contact positions to those at initialization.
The frame is expressed in the palm frame so that the lift is not treated as an error, and it is reinitialized when the contact set changes.
The desired object wrench is computed by a proportional-derivative controller as
\begin{equation}
\boldsymbol{F}_d =
\begin{bmatrix}
k_{pf}(\boldsymbol{x}_{v,0}-\boldsymbol{x}_v)
-k_{df}\dot{\boldsymbol{x}}_v \\
k_{pm}\operatorname{Log}(\boldsymbol{R}_v^\top)
-k_{dm}\boldsymbol{\omega}_v
\end{bmatrix},
\label{eq:jtgfo_pd}
\end{equation}
where $k_{pf}$ and $k_{df}$ are the proportional and derivative gains for the position, $k_{pm}$ and $k_{dm}$ are those for the orientation, $\boldsymbol{x}_{v,0}$ is the initial frame origin,
$\operatorname{Log}(\cdot)$ maps a rotation to its rotation vector,
and $\boldsymbol{\omega}_v$ is the angular velocity of the frame.
With fewer than three non-collinear contacts, only the translational component is regulated.

The grasp matrix $\boldsymbol{G}_v\in\mathbb{R}^{6\times3N_c}$ of the $N_c$ contacts is constructed as in~\eqref{eq:contact_wrench_matrix}, with the torques taken about $\boldsymbol{x}_v$ and without the scaling by $1/\rho$.
The desired contact forces are obtained by solving
\begin{align}
\boldsymbol{f}_c
&= \boldsymbol{G}_v^{\#}\boldsymbol{F}_d
+ \boldsymbol{Z}\boldsymbol{y}^*,
\label{eq:jtgfo_f}\\
\boldsymbol{y}^*
&= \arg\min_{\boldsymbol{y}}\|\boldsymbol{y}\|^2
\quad \text{s.t.}\quad
\boldsymbol{n}_i^\top\boldsymbol{f}_i \geq f_{\min},
\notag\\
&\qquad
\|\boldsymbol{f}_i-
(\boldsymbol{n}_i^\top\boldsymbol{f}_i)\boldsymbol{n}_i\|
\leq \mu\boldsymbol{n}_i^\top\boldsymbol{f}_i,
\notag\\
&\qquad
|\boldsymbol{J}_\theta^\top\boldsymbol{f}_c|
\leq \boldsymbol{\tau}_{\max},
\label{eq:jtgfo_qp}
\end{align}
where $\boldsymbol{G}_v^{\#}$ is the Moore--Penrose pseudoinverse of $\boldsymbol{G}_v$,
the columns of $\boldsymbol{Z}$ form an orthonormal basis of the null space of $\boldsymbol{G}_v$,
$\boldsymbol{f}_i$ is the force at contact $i$, $f_{\min}$ is the minimum normal force, $\mu$ is the friction coefficient,
$\boldsymbol{J}_\theta$ is the contact Jacobian of the finger joints, and $\boldsymbol{\tau}_{\max}$ is the joint torque at the motor current limit.
The optimization minimizes the internal forces subject to the minimum normal force and friction cone constraints at every contact and the joint torque limits.
The desired contact forces are mapped to the joint torques $\boldsymbol{\tau}=\boldsymbol{J}_\theta^\top\boldsymbol{f}_c$ and converted to motor currents using the current-to-torque mapping of the motors.
These contact forces are commanded in feedforward rather than measured, and binary contact sensing is therefore sufficient for JT-GFO.

\textbf{JT-GFO implementation.}
The optimization in~\eqref{eq:jtgfo_qp} is solved at each control cycle with the current contact set.
When it is infeasible, a relaxed problem that minimizes the wrench residual under the same constraints is solved instead, and the hand holds its joint positions if the residual exceeds a predefined threshold.
A null-space task holds the fingers that are not in contact and damps the internal motions of the hand, and its projector is recomputed and blended over several control cycles when the contact set changes.
We set $k_{pf}=100$~N/m, $k_{df}=2$~N\,s/m,
$k_{pm}=0.5$~N\,m/rad, $k_{dm}=0.01$~N\,m\,s/rad,
and $\mu=0.5$.
The minimum normal force was set to $f_{\min}=0.8$~N, at which the mean joint current matched that measured on the final CR-Grasp grasps under the same current limit.
All parameters were kept fixed across objects and grasp planners.
As with CR-Grasp, JT-GFO trials with fewer than two sensors in contact after the initial grasp were counted as failures.

\textbf{Overall performance.}
We first evaluated CR-Grasp with T(R,O) Grasp as the upstream planner and refer to this setting as the main experiment.
As shown in Table~\ref{tab:per_object}, CR-Grasp improves the grasping success rate on all ten objects and increases the average from $54.0\%$ to $88.7\%$.
The largest improvements are obtained on objects with complex geometry or with surfaces that are challenging for visual perception.
For example, the success rate increases from $43.3\%$ to $86.7\%$ on the geometrically complex power drill, from $43.3\%$ to $83.3\%$ and $80.0\%$ on the reflective bleach cleanser and mustard container, respectively, and from $60.0\%$ to $96.7\%$ on the specular plastic wine glass.
These results show that refining the grasp with contact feedback reduces the mismatch between the visually planned grasp and the actual hand-object contacts.

With T(R,O) Grasp, D(R,O) Grasp, and CEDex, JT-GFO improves the average success rate by $6.0$, $9.3$, and $7.0$ percentage points, respectively, whereas CR-Grasp improves it by $34.7$, $39.3$, and $37.7$ percentage points.
As shown in Fig.~\ref{fig:forest}, the $95\%$ confidence intervals of the improvements achieved by the two methods do not overlap for any planner, and those of JT-GFO include zero for T(R,O) Grasp and CEDex.
These results demonstrate the benefit of optimizing the grasp pose to establish new contacts, rather than regulating the forces on the initial contacts alone.

As shown in Fig.~\ref{fig:anatomy}, the number of sensors in contact on the plastic wine glass increases from 3 to 8 over the three refinement iterations, and the objective $\mathcal{E}$ decreases from $2.63$ after the first iteration to $1.18$ after the third.
This indicates that CR-Grasp progressively improves the contact configuration rather than executing the visually planned grasp unchanged.
Fig.~\ref{fig:grasp_series} shows similar refinement on the coffee can, the cookie box, and the power drill, and the final grasps in Fig.~\ref{fig:grasp_finish} show that CR-Grasp produces stable contact configurations on objects with different shapes and sizes.

\textbf{Grasp quality and number of contacts.}
As shown in Table~\ref{tab:q1}, CR-Grasp improves $Q_1$ on all ten objects and increases the average from $0.092$ to $0.216$, a $2.35$-fold increase (two-sided Wilcoxon signed-rank test, $p=0.002$).
Table~\ref{tab:contact} further shows that the number of sensors in contact increases on all ten objects, and its average over the 274 trials in which refinement starts rises from $3.6$ to $8.1$.
These results indicate that the additional contacts established by CR-Grasp contribute to the improvement in grasp quality.

\begin{table}[!t]
\centering
\vspace{0.6em}
\caption{Ferrari--Canny metric $Q_1$~\cite{ferrari1992planning} of the initial and refined grasps. Results are computed over the 274 trials in which refinement starts.}
\label{tab:q1}
\vspace{-0.4em}
\begin{tabular}{l | c c}
\toprule
Object & $Q_1(\boldsymbol{g}_0)$ & $Q_1(\boldsymbol{g}^*)$ \\
\midrule
Instant noodle cup (a)       & 0.063 & \textbf{0.181} \\
Mouse plush toy (b)        & 0.034 & \textbf{0.099} \\
White lithium grease (c)      & 0.215 & \textbf{0.248} \\
White doll (d)       & 0.079 & \textbf{0.234} \\
Cookie box (e)       & 0.092 & \textbf{0.197} \\
Bleach cleanser (g)  & 0.144 & \textbf{0.270} \\
Power drill (h)      & 0.043 & \textbf{0.173} \\
Mustard container (i)   & 0.064 & \textbf{0.265} \\
Plastic wine glass (j)       & 0.139 & \textbf{0.237} \\
Coffee can (k)       & 0.048 & \textbf{0.258} \\
\midrule
\textbf{Avg.}    & 0.092 & \textbf{0.216} \\
\bottomrule
\end{tabular}
\vspace{-1.0em}
\end{table}

\begin{table}[!t]
\centering
\vspace{0.6em}
\caption{Number of sensors in contact $N_c$ of the initial and refined grasps, reported as mean $\pm$ standard deviation. Here, $n$ denotes the number of trials in which refinement starts for each object.}
\label{tab:contact}
\vspace{-0.4em}
\begin{tabular}{l | c | c c}
\toprule
Object & $n$ & $N_c(\boldsymbol{g}_0)$ & $N_c(\boldsymbol{g}^*)$ \\
\midrule
Instant noodle cup (a)        & 27 & $3.1 \pm 0.5$ & $\mathbf{7.8 \pm 0.6}$ \\
Mouse plush toy (b)         & 26 & $3.3 \pm 0.6$ & $\mathbf{6.3 \pm 0.7}$ \\
White lithium grease (c)        & 28 & $4.5 \pm 0.7$ & $\mathbf{8.9 \pm 0.7}$ \\
White doll (d)        & 26 & $3.1 \pm 0.7$ & $\mathbf{8.5 \pm 0.7}$ \\
Cookie box (e)        & 27 & $4.3 \pm 0.7$ & $\mathbf{7.9 \pm 0.6}$ \\
Bleach cleanser (g)   & 28 & $4.0 \pm 0.7$ & $\mathbf{8.8 \pm 0.8}$ \\
Power drill (h)       & 28 & $3.3 \pm 0.7$ & $\mathbf{8.0 \pm 0.7}$ \\
Mustard container (i) & 27 & $3.3 \pm 0.6$ & $\mathbf{8.0 \pm 1.1}$ \\
Plastic wine glass (j)        & 29 & $3.3 \pm 0.5$ & $\mathbf{8.1 \pm 0.5}$ \\
Coffee can (k)        & 28 & $3.7 \pm 1.0$ & $\mathbf{8.9 \pm 0.6}$ \\
\midrule
\textbf{Overall}  & 274 & $3.6 \pm 0.8$ & $\mathbf{8.1 \pm 1.0}$ \\
\bottomrule
\end{tabular}
\vspace{-1.0em}
\end{table}

\begin{figure*}[!t]
    \centering
    \includegraphics[width=\linewidth]{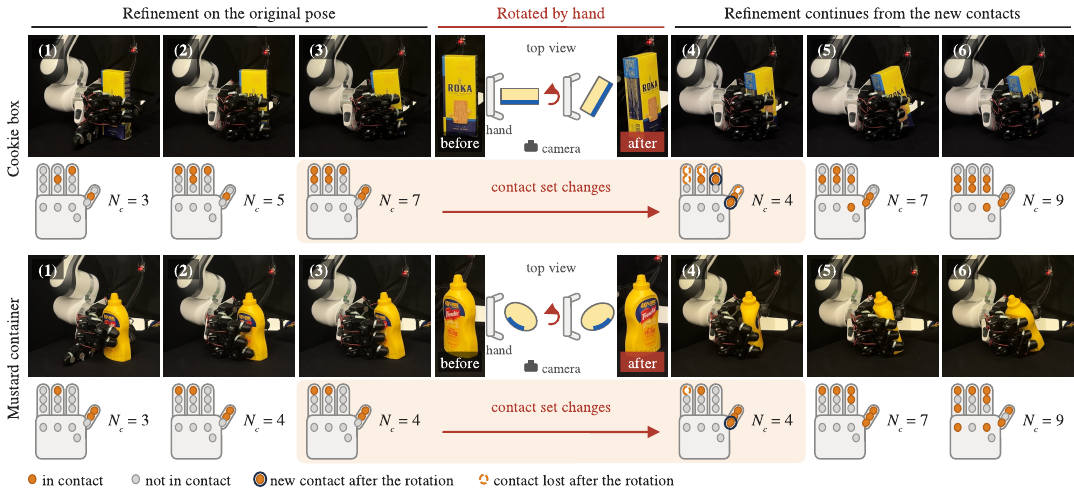}
    \vspace{-1.2em}
    \caption{Grasp refinement under in-process object disturbances on the cookie box (top) and the mustard container (bottom). Frames (1)--(3) show the initial grasp and the first two refinement iterations. The object is then rotated by hand, as illustrated in the top-view schematics, and frames (4)--(6) show the following three refinement iterations. The contact maps show the sensors in contact, with solid and dashed rings marking the contacts gained and lost after the rotation, respectively. CR-Grasp continues the refinement from the updated contact readings, without new visual observations or re-planning.}
    \label{fig:contact_adaptation}
\end{figure*}

\subsection{Robustness to In-Process Object Disturbance}
\label{sec:robustness}

To evaluate the robustness of CR-Grasp to object motion during execution, we extended the refinement process to five iterations and rotated the object by hand after the second iteration, while the hand was retreated.
We used the cookie box and the mustard container, whose rotation changes the hand-object contacts.

As shown in Fig.~\ref{fig:contact_adaptation}, the rotation changes the contact set on both objects, and the number of sensors in contact on the cookie box drops from 7 to 4. CR-Grasp then continues the refinement from the updated contact readings and increases the number of sensors in contact to 9 on both objects, achieving stable final grasps without new visual observations or re-planning. These examples show that CR-Grasp can compensate for object motion during grasp execution, since the contact wrench term follows the observed contacts rather than the pre-contact visual estimate.

\begin{figure}[!t]
    \centering
    \includegraphics[width=\linewidth]{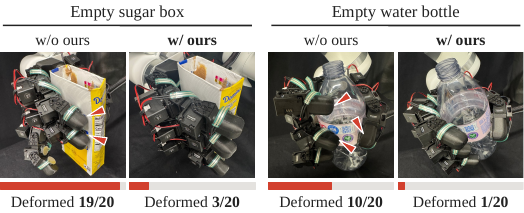}
    \caption{Grasping deformable objects with open-loop execution (w/o ours) and CR-Grasp (w/ ours). The objects are an empty sugar box (left) and an empty plastic water bottle (right). Red arrowheads indicate visible deformation caused by excessive finger closure, and the bars below the images show the number of trials with visible deformation out of 20. CR-Grasp reduces object deformation while achieving stable grasps.}
    \label{fig:deformable}
\end{figure}

\begin{table}[!t]
    \centering
    \vspace{0.6em}
    \caption{Success rate (SR) and deformation rate (DR) on deformable objects. Both are reported in percentages over 20 trials per object for each method.}
    \label{tab:deformable}
    \vspace{-0.8em}
    \begin{tabular}{l | c c | c c}
        \toprule
        \multirow{2}{*}{Method} & \multicolumn{2}{c|}{Sugar box (l)} & \multicolumn{2}{c}{Water bottle (f)} \\
         & SR $\uparrow$ & DR $\downarrow$ & SR $\uparrow$ & DR $\downarrow$ \\
        \midrule
        Open-loop & $55.0$ & $95.0$ & $45.0$ & $50.0$ \\
        \textbf{w/ CR-Grasp} & $\mathbf{90.0}$ & $\mathbf{15.0}$ & $\mathbf{95.0}$ & $\mathbf{5.0}$ \\
        \bottomrule
    \end{tabular}
    \vspace{-1.0em}
\end{table}

\subsection{Grasping Deformable Objects}
\label{sec:deformable}

To evaluate whether CR-Grasp reduces excessive finger closure on deformable objects, we used an empty sugar box and an empty plastic water bottle, with 20 trials per object for each method.

As shown in Table~\ref{tab:deformable}, compared with open-loop execution, CR-Grasp increases the success rate from $55.0\%$ to $90.0\%$ on the sugar box and from $45.0\%$ to $95.0\%$ on the water bottle, while reducing the deformation rate from $95.0\%$ to $15.0\%$ and from $50.0\%$ to $5.0\%$, respectively.
As shown in Fig.~\ref{fig:deformable}, open-loop execution closes the fingers to the planned joint angles and deforms both objects, whereas CR-Grasp stops each finger once contact is detected and refines the grasp from the contact readings.
These results indicate that contact feedback reduces object deformation while also improving the grasping success rate.

\begin{figure}[!t]
    \centering
    \includegraphics[width=\linewidth]{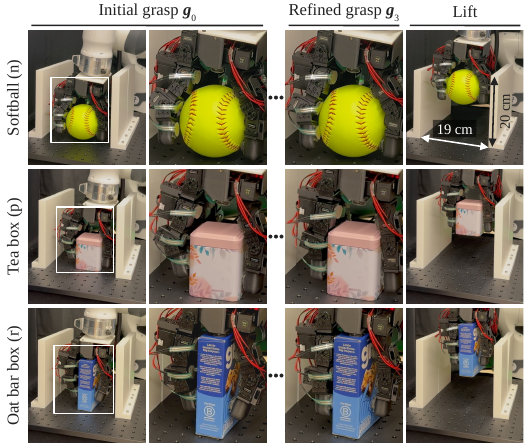}
    \caption{Closed-loop grasp refinement in confined spaces. The objects are placed between two vertical walls, 19~cm apart and 20~cm high. From top to bottom, the three rows correspond to the softball, the tea box, and the oat bar box, and each row shows the initial grasp $\boldsymbol{g}_0$, close-up views of the initial and refined grasps, and the final lift. CR-Grasp refines the grasp while maintaining contact with the object, without opening the fingers or retreating.}
    \label{fig:confined}
\end{figure}

\subsection{Refinement in Confined Spaces}
\label{sec:confined}

The default refinement procedure requires clearance for the fingers to open and the hand to retreat between iterations, which is not available in confined settings such as reaching into a bag or between shelf dividers.
To evaluate CR-Grasp in such settings, we placed three objects between two vertical walls, 19~cm apart and 20~cm high, as shown in Fig.~\ref{fig:confined}.
The same objective and parameters were used, but each optimized grasp was executed while maintaining contact with the object, without opening the fingers or retreating.
Open-loop execution in the same setup served as the baseline.

As shown in Table~\ref{tab:confined}, CR-Grasp improves the success rate on all three objects and increases the average from $54.4\%$ to $86.7\%$.
The softball has the lowest success rate both before and after refinement, because it is large relative to the LEAP Hand and can be held stably only when the fingers are placed accurately around it.
These results show that CR-Grasp can also refine grasps in confined spaces where regrasping is infeasible. The differences between regrasp-based and continuous refinement are further discussed in Sec.~\ref{sec:discussion_regrasp}.

\begin{table}[!t]
    \centering
    \vspace{0.6em}
    \caption{Grasping success rates (\%) in confined spaces. CR-Grasp refines the grasp while maintaining contact with the object.}
    \label{tab:confined}
    \vspace{-0.4em}
    \footnotesize
    \setlength{\tabcolsep}{4pt}
    \renewcommand{\arraystretch}{1.15}
    \begin{tabular}{l|cc}
        \toprule
        Object & Open-loop & \textbf{w/ CR-Grasp} \\
        \midrule
        Softball (n)                       & 43.3 & \textbf{76.7} \\
        Tea box (p)                        & 60.0 & \textbf{90.0} \\
        Oat bar box (r)    & 60.0 & \textbf{93.3} \\
        \midrule
        \textbf{Avg.}                      & 54.4 & \textbf{86.7} \\
        \bottomrule
    \end{tabular}
    \vspace{-1.0em}
\end{table}

\subsection{Generalization Across Grasp Planners}
\label{sec:exp_generality}

To evaluate generalization across grasp planners, we applied CR-Grasp to the three point-cloud-based planners, T(R,O) Grasp, D(R,O) Grasp, and CEDex, with the same experimental setup and parameters.

As shown in Table~\ref{tab:per_object}, although the average success rates of the three planners under open-loop execution range from $47.3\%$ to $54.0\%$, CR-Grasp improves them to between $86.7\%$ and $88.7\%$.
These results demonstrate that CR-Grasp can complement different upstream grasp planners without parameter retuning.

\subsection{Generalization Across Dexterous Hands}
\label{sec:exp_hands}

To evaluate generalization across dexterous hands, we applied CR-Grasp to the Allegro Hand, which differs from the LEAP Hand in link geometry and joint layout.
Only the kinematic parameters of the hand and the calibrated sensor positions and normals were replaced (Sec.~\ref{sec:problem}), while the objective, the optimizer, and all parameters remained unchanged.

\begin{figure*}[t]
    \centering
    \vspace{0.6em}
    \includegraphics[width=\linewidth]{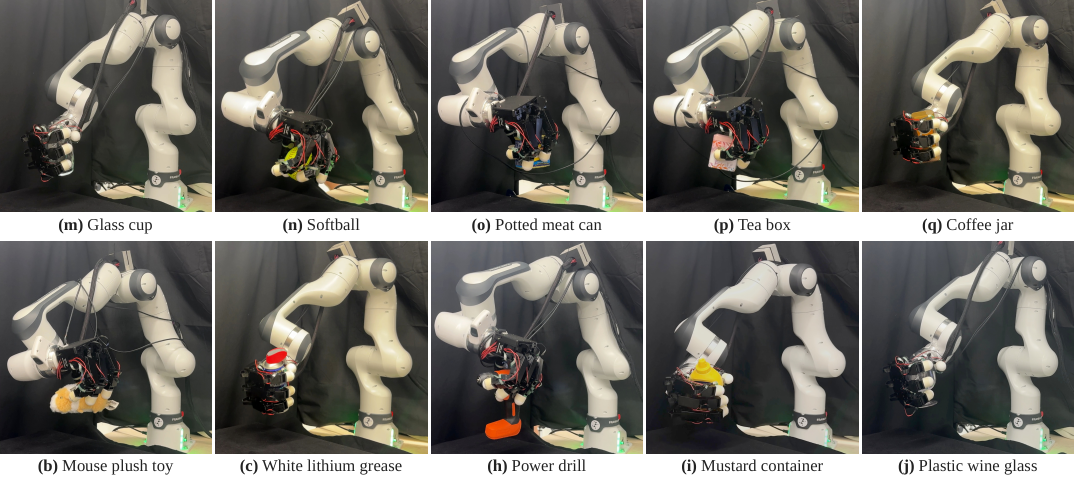}
    \vspace{-1.8em}
    \caption{Successful grasps refined by CR-Grasp with the Allegro Hand on ten objects. The top row shows the five new objects and the bottom row shows the five objects shared with the LEAP Hand experiments, labeled as in Fig.~\ref{fig:objects}. The objective and parameters are the same as those used with the LEAP Hand.}
    \vspace{-1.0em}
    \label{fig:allegro_finish}
\end{figure*}

As shown in Table~\ref{tab:allegro}, CR-Grasp improves the success rate on all ten objects and increases the average from $55.7\%$ to $90.0\%$, an improvement of $34.3$ percentage points, comparable to the $34.7$ percentage points obtained with the LEAP Hand in the main experiment.
On the five objects shared with the LEAP Hand experiments, CR-Grasp increases the average success rate from $54.0\%$ to $88.7\%$ with the LEAP Hand and from $53.3\%$ to $90.0\%$ with the Allegro Hand.
The five new objects reach the same average of $90.0\%$, which indicates that the result holds on objects not used in the LEAP Hand experiments.
Fig.~\ref{fig:allegro_finish} shows successful refined grasps with the Allegro Hand on the ten objects.

Together with the results in Sec.~\ref{sec:exp_generality}, these results demonstrate that CR-Grasp generalizes across grasp planners and dexterous hands without additional training or parameter retuning.

\begin{table}[!t]
    \centering
    \vspace{0.6em}
    \caption{Grasping success rates (\%) with the Allegro Hand. The first five objects are new, and the other five are shared with the LEAP Hand experiments.}
    \label{tab:allegro}
    \vspace{-0.4em}
    \footnotesize
    \setlength{\tabcolsep}{4pt}
    \renewcommand{\arraystretch}{1.15}
    \begin{tabular}{l|cc}
        \toprule
        Object & Open-loop & \textbf{w/ CR-Grasp} \\
        \midrule
        Glass cup (m)              & 36.7 & \textbf{80.0} \\
        Softball (n)               & 56.7 & \textbf{86.7} \\
        Potted meat can (o)        & 66.7 & \textbf{96.7} \\
        Tea box (p)                & 60.0 & \textbf{93.3} \\
        Coffee jar (q)             & 70.0 & \textbf{93.3} \\
        Mouse plush toy (b)        & 66.7 & \textbf{93.3} \\
        White lithium grease (c)   & 56.7 & \textbf{93.3} \\
        Power drill (h)            & 46.7 & \textbf{80.0} \\
        Mustard container (i)      & 53.3 & \textbf{86.7} \\
        Plastic wine glass (j)     & 43.3 & \textbf{96.7} \\
        \midrule
        \textbf{Avg.}              & 55.7 & \textbf{90.0} \\
        \bottomrule
    \end{tabular}
    \vspace{-1.0em}
\end{table}

\subsection{Ablation Study}
\label{sec:ablation}

To evaluate the contribution of each component, we conducted ablation studies under the same protocol as the main experiment.

\subsubsection{Contact Grasp Center Estimation}

To evaluate the effectiveness of the contact grasp center $\boldsymbol{p}_c$, we replaced it with the center of the object point cloud as the reference point for contact torques, as in conventional grasp optimization (Sec.~\ref{sec:center}), while keeping all other components unchanged.

As shown in Table~\ref{tab:ablation_center}, the contact grasp center improves the average success rate from $65.7\%$ to $88.7\%$ and reduces the standard deviation across objects from $9.7$ to $5.0$ percentage points.
These results indicate that estimating the reference point from the observed contacts provides a more reliable basis for grasp refinement than the visual estimate, which is affected by perception errors.

\subsubsection{Overall Objective Components}

To evaluate the contribution of each term in the overall objective, we added the three terms progressively.
As shown in Table~\ref{tab:ablation_loss}, using only the contact wrench term increases the success rate from $54.0\%$ under open-loop execution to $71.0\%$.
Adding the regularization term further improves the success rate to $75.3\%$, and adding the visual proximity term yields the highest success rate of $88.7\%$.

These results highlight the complementary roles of the three terms.
The contact wrench term improves the configuration of the observed contacts, the regularization term limits the deviation of the finger joint angles from the initial grasp, and the visual proximity term encourages new contacts to form.

\begin{table}[!t]
    \centering
    \vspace{0.6em}
    \caption{Ablation study on the reference point for contact torques. Success rates (\%) are reported as mean $\pm$ standard deviation across ten objects.}
    \label{tab:ablation_center}
    \vspace{-0.8em}
    \begin{tabular}{l | c}
        \toprule
        Reference point & SR $\uparrow$ \\
        \midrule
        Center of object point cloud & $65.7 \pm 9.7$ \\
        Contact grasp center $\boldsymbol{p}_c$ & $\mathbf{88.7 \pm 5.0}$ \\
        \bottomrule
    \end{tabular}
    \vspace{-1.0em}
\end{table}

\begin{table}[!t]
    \centering
    \vspace{0.6em}
    \caption{Ablation study on the terms of the overall objective. Success rates (\%) are averaged over ten objects, and the first row corresponds to open-loop execution.}
    \label{tab:ablation_loss}
    \vspace{-0.8em}
    \begin{tabular}{c c c | c}
        \toprule
        $\mathcal{E}_{\mathrm{con}}$ & $\mathcal{E}_{\mathrm{reg}}$ & $\mathcal{E}_{\mathrm{vis}}$ & SR $\uparrow$ \\
        \midrule
        \xmark & \xmark & \xmark & $54.0$ \\
        \cmark & \xmark & \xmark & $71.0$ \\
        \cmark & \cmark & \xmark & $75.3$ \\
        \cmark & \cmark & \cmark & $\mathbf{88.7}$ \\
        \bottomrule
    \end{tabular}
    \vspace{-1.0em}
\end{table}

\subsection{Failure Case Analysis}
\label{sec:failure}

\begin{figure}[!t]
    \centering
    \includegraphics[width=\columnwidth]{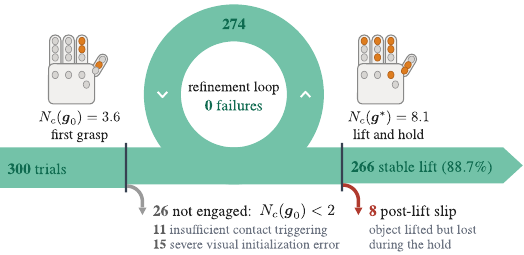}
    \caption{Failure analysis of the 300 CR-Grasp trials in the main experiment. Among them, 26 trials have fewer than two sensors in contact after the initial grasp and end without refinement, 11 because of a poor initial grasp pose and 15 because of severe errors in the initial visual estimate. The remaining 274 trials complete the refinement, and eight of them slip after lifting, resulting in 266 successful trials (88.7\%). The mean number of sensors in contact increases from 3.6 to 8.1 after refinement. The two contact maps show the first and last grasps of the example in Fig.~\ref{fig:anatomy}.}
    \label{fig:failure}
    \vspace{-1.0em}
\end{figure}

To analyze the failure cases, we examined the 34 failed trials among the 300 trials of the main experiment.
As illustrated in Fig.~\ref{fig:failure}, none of the failures occurs within the refinement loop.
Of the 34 failures, 26 trials have fewer than two sensors in contact after the initial grasp and end without refinement.
Among them, 11 trials form insufficient contacts because of a poor initial grasp pose, whereas in the other 15, severe errors in the initial visual estimate place the hand too far from the object to make any contact.
Since these trials were counted as failures without attempting a lift with $\boldsymbol{g}_0$, this protocol can only lower the reported success rate of CR-Grasp.

The remaining eight failures occur after refinement, when the object slips during lifting or holding.
These failures occur on the bleach cleanser, the mustard container, and the power drill (three, three, and two trials, respectively), suggesting that grasp stability is also affected by the weight and friction of the object, which are not modeled in the refinement objective.

These results reveal two limitations of CR-Grasp, namely its dependence on sufficient initial contacts and the lack of payload and contact force modeling.
Possible remedies are discussed in Sec.~\ref{sec:limitations}.

\section{Discussion}
\label{sec:discussion}

\subsection{Contact Feedback and Perception Error}

The experimental results show that CR-Grasp is robust to errors in the visual estimate, as observed in the comparison with baselines (Sec.~\ref{sec:overall}), the in-process disturbance experiment (Sec.~\ref{sec:robustness}), and the ablation study on the contact grasp center (Table~\ref{tab:ablation_center}). We attribute this robustness to the contact wrench term, whose grasp matrix $\boldsymbol{G}(\boldsymbol{g})$ and contact grasp center $\boldsymbol{p}_{c}$ are both computed from the binary contact readings and the forward kinematics of the hand. Unlike the visual proximity term, the contact wrench term does not depend on the object point cloud $\mathcal{O}$, and errors in $\mathcal{O}$ caused by specular surfaces, occlusion, or object motion after perception do not affect it. The visual proximity term has a small weight and complements the contact wrench term by drawing the sensors not yet in contact toward the object, favoring new contacts (Sec.~\ref{sec:ablation}). Furthermore, since the contact wrench term depends on the positions and normals of the contacts rather than on the contact forces, binary contact readings are sufficient, allowing CR-Grasp to use low-cost contact sensors without force calibration.

\subsection{Regrasp-Based and Continuous Refinement}
\label{sec:discussion_regrasp}

By default, CR-Grasp regrasps the object in each refinement iteration, opening the fingers and retreating the hand before executing the optimized grasp. This design follows from two assumptions of the optimizer. The binary contact readings are held fixed within each iteration (Sec.~\ref{sec:contact_model}), which assumes that the same sensors remain in contact while the next grasp is reached, and the visual proximity term assumes that the object remains in place. Regrasping releases the existing contacts before the hand moves, and the contacts are read again after each execution. If the object shifts while the fingers close, as observed for the coffee can and the cookie box in Fig.~\ref{fig:grasp_series}, the next iteration therefore reads the contacts from the shifted object. Since each finger stops closing once contact is detected, this procedure also avoids excessive finger closure and reduces object deformation (Sec.~\ref{sec:deformable}). In contrast, continuous refinement moves the fingers along the object while maintaining contact, which can cause sliding or rolling contacts and displace the object. Predicting such motion requires reasoning about contact modes and friction cones~\cite{chavandafle2018motion, chavandafle2018stable} or rolling-contact kinematics on a surface model of the object~\cite{murray1994mathematical}, which is not available during execution. Previous studies have also observed object displacement during continuous tactile adjustment~\cite{liu2022multi} or used an external fixture to hold the object~\cite{lee2025high}, and regrasp-based refinement is commonly used in tactile grasping~\cite{calandra2018more, wu2019mat, wang2025tacrefinenet, defarias2021simultaneous}. Nevertheless, when there is no clearance for the fingers to open, CR-Grasp can still refine the grasp without regrasping, increasing the average success rate in confined spaces from 54.4\% to 86.7\% (Sec.~\ref{sec:confined}).

\subsection{Limitations and Future Work}
\label{sec:limitations}

The proposed CR-Grasp also has some limitations. First, refinement starts only when the initial grasp forms at least two contacts, and 26 of the 300 trials in the main experiment ended without refinement for this reason (Sec.~\ref{sec:failure}). These trials could be recovered by re-planning the initial grasp from a new visual observation or by moving the hand toward the object until at least two contacts are established. Second, the refinement objective does not account for the payload, and the object slipped after lifting in eight trials with the bleach cleanser, the mustard container, and the power drill. Incorporating the payload into the objective could improve the stability of such grasps. Third, binary contact sensing provides no force information, which limits CR-Grasp in tasks that require force regulation, such as placing a fragile object under a target force. This could be addressed by combining the binary readings with coarse contact force estimates. Finally, the accuracy of the contact positions and normals is limited by the spatial resolution and coverage of the sensor array, which could be improved with denser tactile sensing.

\section{Conclusion}
\label{sec:conclusion}
In this paper, we propose CR-Grasp, a training-free dexterous grasp optimization framework that refines visually planned grasps using physical contact feedback during execution. The key idea is to fix the binary contact readings within each refinement iteration, so that a contact-based grasp stability objective becomes differentiable with respect to the grasp pose through forward kinematics. CR-Grasp consists of a differentiable contact optimizer, which estimates a contact grasp center from the observed contacts and optimizes the wrist pose and finger joint angles toward force closure, and a closed-loop grasping system, which repeats the optimization with the contacts observed after each execution. The results show that CR-Grasp improves the average success rate over open-loop execution by 34.7 to 39.3 percentage points across three grasp planners, reducing the mismatch between visually planned grasps and the actual hand-object contacts. 
Moreover, a force-regulation baseline with the same sensing and initial grasp improves the success rate by at most 9.3 percentage points, which shows that the improvement of CR-Grasp comes from changing the grasp pose rather than regulating the forces on the initial contacts. CR-Grasp also generalizes to a second dexterous hand without parameter retuning, reduces the deformation of deformable objects, and refines grasps in confined spaces where the fingers cannot open, offering a practical pathway to reliable dexterous grasping with low-cost contact sensors. In the future, we aim to recover grasps that form fewer than two initial contacts, to account for the payload in the objective, and to combine binary contact sensing with coarse force estimation for tasks that require force regulation.

\bibliographystyle{IEEEtran}
\bibliography{references}

\end{document}